\documentclass[letterpaper]{article} 
\usepackage[ccby]{aaai2027}  
\usepackage[hyphens]{url}  
\usepackage{graphicx} 
\usepackage{natbib}  
\usepackage{caption} 
\usepackage{algorithm}
\usepackage{algorithmic}
\usepackage{xcolor}
\usepackage{amsfonts}
\usepackage{amsmath}
\newcommand{\lbz}[1]{\textcolor{black}{#1}}
\newcommand{\bz}[1]{\textcolor{black}{#1}}

\newcommand{\ric}[1]{\textcolor{black}{#1}}
\newcommand{\javier}[1]{\textcolor{black}{#1}}
\newcommand{\refi}[1]{\textcolor{black}{#1}}
\newcommand{\revb}[1]{\textcolor{black}{#1}}
\usepackage{multirow}
\usepackage[most]{tcolorbox}
\usepackage{amssymb}

\definecolor{casegray}{gray}{0.45}
\definecolor{okgreen}{HTML}{1a7f37}
\definecolor{badred}{HTML}{c62828}

\newcommand{\correctbadge}{\textcolor{okgreen}{\sffamily\bfseries\scriptsize $\checkmark$~CORRECT}}
\newcommand{\wrongbadge}{\textcolor{badred}{\sffamily\bfseries\scriptsize $\times$~WRONG}}

\newcounter{casestudy}
\newcommand{\casestudy}[1]{%
  \refstepcounter{casestudy}%
  \subsection*{Case \thecasestudy: #1}}

\newtcolorbox[auto counter, number within=casestudy,
  number freestyle={\noexpand\thecasestudy\noexpand\alph{\tcbcounter}}]%
  {casebox}[3][]{%
  breakable, enhanced,
  colback=white, colframe=black!60,
  boxrule=0.5pt, arc=1.5pt,
  left=6pt, right=6pt, top=4pt, bottom=4pt,
  title={\small\rmfamily\bfseries Case~\thetcbcounter\quad\mdseries #2\hfill #3},
  colbacktitle=black!5, coltitle=black,
  #1}

\newcommand{\thinkmark}{%
  \par\medskip\noindent
  {\centering\color{casegray}%
   \rule[0.5ex]{0.28\linewidth}{0.4pt}\;%
   {\scriptsize\ttfamily </think>}%
   \;\rule[0.5ex]{0.28\linewidth}{0.4pt}\par}\medskip}

\newenvironment{trace}{\par\footnotesize\rmfamily\frenchspacing
  \setlength{\parskip}{2pt}\setlength{\parindent}{0pt}}{\par}

\usepackage{newfloat}
\usepackage{listings}
\DeclareCaptionStyle{ruled}{labelfont=normalfont,labelsep=colon,strut=off} 
\floatstyle{ruled}
\newfloat{listing}{tb}{lst}{}
\floatname{listing}{Listing}

\usepackage{booktabs}

\title{SAMPO: A Self-Adaptive Reasoning Framework for UIE via Masked Preference Optimization}
\author{
    Lubingzhi Guo, Zixuan Yi, Javier Sanz-Cruzado, Richard McCreadie
}
\affiliations{
    University of Glasgow\\

    \{l.guo.1, z.yi.1\}@research.gla.ac.uk, \{javier.sanz-cruzadopuig, richard.mccreadie\}@glasgow.ac.uk
}

\begin{document}

\maketitle

\begin{abstract}
\looseness -1 Universal Information Extraction (UIE) \refi{systems translate} free text into structured knowledge \refi{automatically given a set of target information types to look for. They are an important foundational technology for the construction of knowledge bases and are increasingly \revb{relevant to} agentic AI to extract key facts from long contexts. Developing UIE systems is training-intensive; generative models learn from large UIE datasets to increase the range of information types they can accurately recognise. However, it is now common for UIE models be asked to extract content for ad-hoc tasks for which no training \revb{data} exists.}  
\refi{In this paper, we argue that \revb{stacking more training datasets is not the only answer; models can learn how to reason more effectively about unseen tasks,}
and we introduce a new learning framework,} SAMPO (Self-Adaptive Reasoning via Masked Preference Optimization), \refi{to do this. SAMPO} \lbz{supervises the reasoning process directly using self-generated
reasoning traces; it learns how to} adapt \ric{the} reasoning \ric{trajectory and stopping criteria} per example, a capability that \ric{we show} transfers to unseen schemas at inference time.
\refi{Through extensive} experiments \refi{over} 26 zero-shot UIE benchmarks, we show that SAMPO \refi{increases extraction effectiveness by a statistically significant margin over \revb{the strongest baseline}, while also reducing thinking tokens (cost) by 26\% on average\revb{, balancing
extraction effectiveness with computational efficiency on unseen
extraction tasks.}}

\end{abstract}

\begin{links}
    \link{Code}{https://github.com/lubingzhiguo/SAMPO}
\end{links}

\section{Introduction}
\looseness -1 Information extraction (IE) converts unstructured text into structured \refi{knowledge, such as} 
entities, relations, and events~\cite{ace2005}, \lbz{\refi{which supports} downstream tasks \refi{including} knowledge base construction and
querying.}
Traditionally, IE models rely on task-specific designs and separate training on annotated datasets~\cite{finref, bioref, newsref}, which limits \refi{each model to a narrow set of predefined target information types (schemas) they were trained for.}
Universal Information Extraction (UIE)~\cite{uie} addresses this limitation by unifying diverse extraction targets under a shared input-output structure, thereby enabling a single model to handle different \refi{extraction} schemas. 
Recent UIE approaches ~\cite{instructuie, gollie} extend this paradigm to instruction-following LLMs via schema-guided generation. 
These approaches prepend label definitions, annotation guidelines, and examples directly to the input prompt as task context. 
Such conditioning allows LLMs to adapt to new schemas, yielding stronger zero-shot generalization. 
To scale this capacity,
\lbz{recent work uses prompt representations to guide routing among multiple fine-tuned modules, further improving generalization to unseen IE tasks~\cite{ecai}. 
However, these instruction-tuning approaches restrict training supervision exclusively to the final structural output, while the core extraction process -- such as interpreting annotation guidelines for span matching and resolving semantic ambiguities -- \ric{are left} completely unsupervised.
These tuned models therefore learn direct input--output mappings that might
be sufficient for seen schemas, but limit generalization to new extraction schemas.}
\bz{A natural \ric{solution would be to instead learn \emph{how to reason} about UIE tasks (using high-quality reasoning traces)}; enabling the model to learn transferable extraction strategies rather than schema-specific mappings. However, generative reasoning is inherently costly~\cite{suistop}, and such models often struggle to scale their reasoning to instance difficulty, inevitably degrading performance by over-thinking simple instances or under-thinking \ric{challenging} ones~\cite{su2025thinking}. \ric{This is a particular problem for UIE, as} task difficulty is highly asymmetric, driven by the relationship between the schema guidelines and the input text.}

\lbz{To address this, we propose \lbz{SAMPO (Self-Adaptive Reasoning via Masked Preference Optimization) for UIE}, a framework that learns to adapt 
reasoning \refi{strategy and} effort at the instance-level directly \bz{from self-generated traces, aiming to balance extraction effectiveness with computational efficiency on zero-shot tasks.}
Specifically, \bz{we propose Budget-aware Alignment, which implicitly encodes the reasoning effort appropriate to each instance}
by evaluating extraction accuracy (F1 score) \bz{and conciseness (reasoning length)} across multiple sampled traces.
We then optimize the reasoning model using a proposed process-bounded Direct Preference Optimization (DPO) objective specifically tailored for UIE tasks.}
By restricting preference learning to the reasoning model's internal reasoning space, our SAMPO framework can dynamically scale the reasoning depth while improving extraction effectiveness on unseen schemas.
Our main contributions are as follows:

\begin{itemize}

\item We propose SAMPO, a framework for zero-shot UIE that performs Budget-aware Preference Alignment, encoding both extraction quality and reasoning budget of sampled traces into preference pairs as instance-level supervision for adaptive reasoning. 

\item We propose a Process-Bounded Masked DPO objective that optimizes internal reasoning quality while isolating final structural output generation from preference supervision, leading to improved effectiveness in UIE. 

\item Extensive experiments over 26 zero-shot UIE benchmarks \refi{spanning four extraction tasks} demonstrate that SAMPO \refi{achieves a statistically significant 1.1\% gain in overall $F_1$ over the strongest baseline, while reducing average thinking token cost by 26\%.}

\end{itemize}

\section{Related Work}

\noindent \ric{\textbf{IE/UIE Task Definition}: Formally, a universal information extraction system takes as input a piece of text $x$ (to extract information from) and a task schema $s$ (describing what type of information to extract). 
The output is a structured answer $a$ (usually in JSON or Python), where the exact format varies across tasks (e.g. \javier{named entity recognition} and relationship extraction have slightly different output forms)~\cite{instructuie, gollie}. Reasoning-based IE/UIE models instead produce tuples $y = (t, a)$, where $t$ is the reasoning trace~\cite{li2025mr}.}\\

\noindent \textbf{Reasoning in Information Extraction}:
\lbz{Explicit reasoning has been incorporated into the information extraction process either through test-time prompting or training-time optimization.
At inference time, ChatIE~\cite{wei2023chatie} and
CoT-ER~\cite{cot_er_2023} instruct LLMs to reason along
human-predefined patterns, using pre-designed templates or annotated demonstrations.}
\lbz{Another line of work integrates reasoning traces directly into the training process as additional supervision signals. 
For example, \citet{wadhwa2023revisiting} distil chain-of-thought (CoT) rationales from GPT-3 using human-written explanations to guide the reasoning format, and transfer them into smaller Flan-T5 model via supervised fine-tuning (SFT).
Across both paradigms, however, the underlying reasoning process relies entirely on human intervention through explicit templates or static demonstrations. Consequently, models are restricted to mimicking invariant analytical patterns when executing new tasks, rather than dynamically scaling their reasoning to match individual schema demands. }\\

\noindent \textbf{Reinforcement Learning \bz{for Adaptive Reasoning}:}
\label{sec:rl_related}
\bz{Reasoning models trained with reinforcement learning (RL) relax this dependence on human demonstrations.}
DeepSeek-R1~\cite{deepseekr1} demonstrates that long-form reasoning can emerge from GRPO~\cite{grpo} with verifiable rewards on pre-trained LLMs, \bz{without reasoning demonstrations. As an alternative to outcome-driven RL, Direct Preference Optimization (DPO)~\cite{rafailov2023dpo} enables fine-tuning directly on comparison pairs without training a reward model. \citet{lahlou-etal-2025-port} apply it to reasoning by contrasting ground-truth rationales with corrupted or weaker-model traces to improve reasoning quality. While these approaches target reasoning quality, \javier{reasoning cost} recently become a concern.}
~\citet{su2025thinking} observed that current reasoning models
overthink simple problems and underthink harder ones, \lbz{suggesting that reasoning effort is not well-matched to input difficulty, leading to unnecessary inference cost and can sometimes degrade accuracy.}
To address this, recent work in NLP has explored adaptive thinking approaches that allocate reasoning effort according to task complexity.
For instance, DAST~\cite{shen2025dast} estimates a per-instance token-length budget from multi-rollout correctness and answer lengths, and leverages preference optimization to discourage over-budget reasoning on easy inputs.
Similarly, 
AdaCtrl~\cite{huang2025adactrl} infers a discrete difficulty tag to modulate reasoning length during training. AdaptThink~\cite{zhang2025adaptthink} instead learns a binary thinking policy that lets easy inputs bypass explicit reasoning entirely. 
\bz{These methods reduce reasoning cost while \javier{not reducing}
accuracy.}\\

\noindent \textbf{\ric{Reinforcement Learning for Information Extraction}}: \bz{Recent work in IE incorporates RL on top of SFT to optimize the reasoning process, with the supervised stage built on reasoning traces distilled from DeepSeek-R1. \citet{huang2026reasoning} apply GRPO to NER, rewarding span-level F1 alongside the structural validity of the output. REAR~\cite{luo2025rear} instead optimizes with PPO~\cite{ppo} for event argument extraction and relation extraction, rewarding extraction correctness and penalizing over-predicted event arguments. While these efforts remain confined} to individual IE tasks, MR-UIE~\cite{li2025mr} extends this paradigm to the UIE setting, applying GRPO after fine-tuning on multi-perspective reasoning traces organized by explicit strategy labels, with a reward combining extraction accuracy and a rule-based process signal. However, despite the exploration capacity of RL, policy optimization in these studies remains bounded by the predefined reasoning pattern space, as updates are constrained to a proximal region around the supervised initialization. \bz{Moreover, none of their reward designs accounts for the cost of reasoning, driving policy updates without regard to the varying reasoning demands of each input.}
\bz{To date, no existing research has investigated adapting the reasoning to instance-level difficulty in zero-shot UIE.}

\bz{To bridge these gaps, an effective zero-shot UIE paradigm requires a threefold strategy: 
(1) Letting reasoning patterns emerge from the model's own ranked trajectories to overcome the reliance on human-predefined templates;
(2) Joint quality–efficiency signals that adapt reasoning depth to instance-level complexity to manage reasoning cost  (3) A process-bounded objective confining updates to the reasoning trace, aligning the rationales rather than task-specific output, to achieve zero-shot generalization. SAMPO is designed around these three principles.}

\section{SAMPO Framework for Zero-shot UIE}
\begin{figure*}[!t]
  \centering  
  \vspace{-1mm}
  \includegraphics[width=0.74\textwidth]{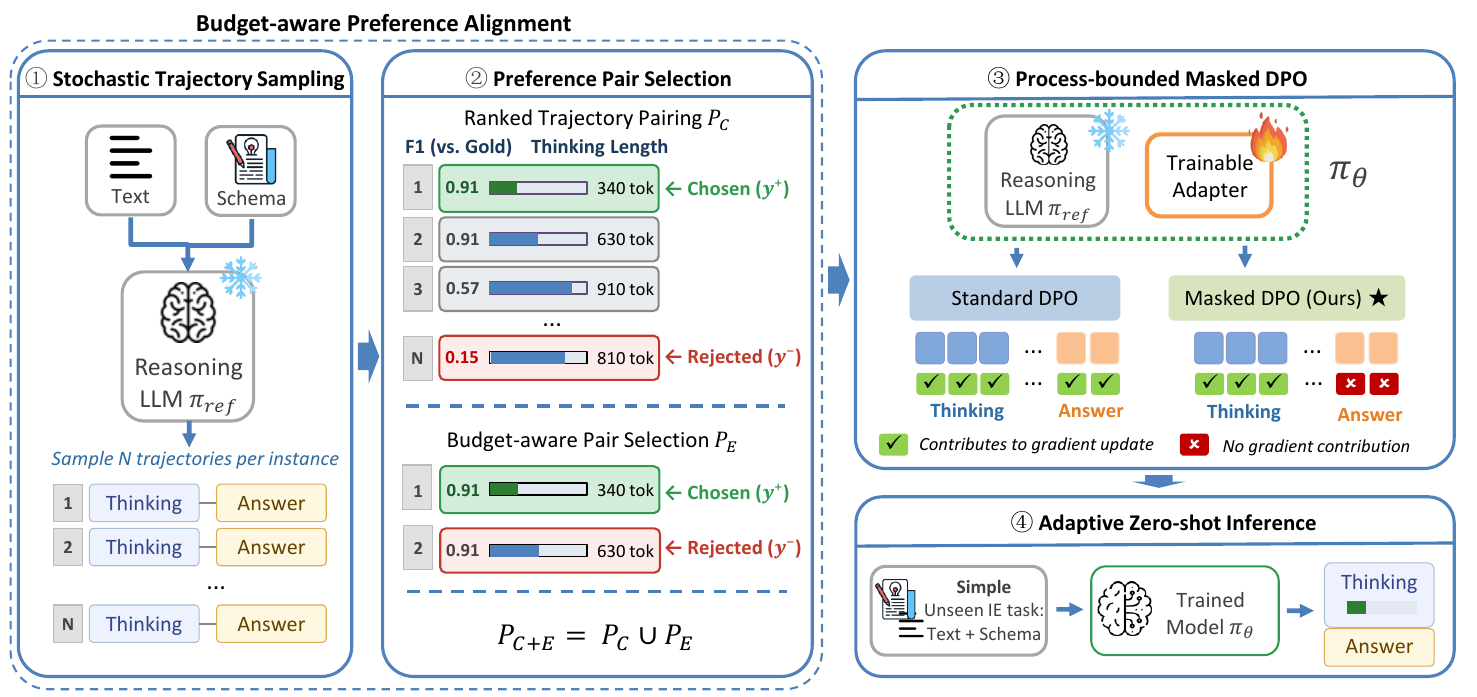}
  \caption{Overview of SAMPO framework}
  \label{fig:framework}
\end{figure*}

\ric{The core idea underpinning SAMPO is that we need to tune reasoning models such that they better understand how to efficiently and effectively think about unseen UIE tasks, i.e. we need them to learn not how to do common tasks well, but learn concise and generalizable thinking strategies. We argue that the best way to do this is via learning on the reasoning traces themselves, rather than training for any particular UIE task(s). As such,} SAMPO's approach is shown in Figure~\ref{fig:framework}, and consists of three stages:
\begin{enumerate}
    \item Sample candidate reasoning traces \bz{$\mathcal{Y}$} from a \lbz{frozen reference \ric{model} $\pi_{\text{ref}}$ \ric{with varying properties (such as trace quality and length) when solving IE tasks}.
    \item \ric{Build a set of preference pairs $\mathcal{P}_{\text{C+E}}$, where pair selection distinguishes accurate vs. inaccurate reasoning, as well as verbose/broad vs. concise/narrowly-focused reasoning.}
    \item Fine-tune \ric{the model $\pi_{\text{ref}}$} (or another model) with a masked DPO objective that confines preference optimization to \emph{\ric{only} the reasoning process} \ric{using preference pairs $\mathcal{P}_{\text{C+E}}$.}}
\end{enumerate}

\subsection{Budget-aware Preference Alignment}

\lbz{To \bz{achieve efficient thinking for} reasoning models in UIE, where \ric{verbose/broad} reasoning yields no accuracy gain on simple instances, we align reasoning effort with each instance through preference \ric{pair} construction. \ric{Prior research into reasoning for IE does not control reasoning effort. However, \citet{shen2025dast} describe an effective means to score instance `difficulty', by measuring} task success rate over repeated rollouts. We adopt this idea but model it differently: we instead encode difficulty into the construction of preference pairs, where the contrast between chosen and rejected traces in a pair jointly covers both the reasoning content and the effort it takes, as follows:}

\paragraph{Stochastic Trajectory Sampling:}

\lbz{To capture how reasoning effort varies on the same instance,} we sample $N$ independent candidate trajectories from $\pi_{\text{ref}}$ for each input context $I = (x, s)$, capping thinking generation at max length $L$:

\begin{equation}
\mathcal{Y} = \{y^{(1)}, y^{(2)}, \dots, y^{(N)}\} \sim \pi_{\text{ref}}(y \mid I)\end{equation}
Each sampled trajectory $y^{(i)} = (t^i, a^i)$ has a reasoning trace $t^i$ \lbz{of length $l^{(i)}$ and }a structured answer $a^i$. Due to stochastic decoding, trace lengths vary across $\mathcal{Y}$, with each $l^i \leq L$.

\paragraph{Ranked Trajectory Pairing:}

\lbz{To turn the sampled trajectories into a preference signal, \ric{referred to as instance \emph{quality}}, we evaluate each trajectory} by comparing its structured output $a^i$ against the ground-truth answer $a^*$ \javier{using $F_1$ score}:
\begin{equation}
\text{Score}(y^{(i)}) = F_1(a^i, a^*)
\end{equation}

\lbz{Ranking $\mathcal{Y}$ by this score, we construct a correctness pair $(y^+, y^-)$ per instance, where $y^+$ is the highest-scoring trajectory and $y^-$ the lowest, subject to the following criteria:}
{\footnotesize
\begin{equation}
\mathcal{P}_{\text{C}}
= \Bigl\{ (y^+, y^-) \;\Big|\;
\begin{aligned}
&\text{Score}(y^+) \ge \tau_1,\;
 \text{Score}(y^-) \le \tau_2,\\
&\text{Score}(y^+) - \text{Score}(y^-) \ge \tau_3
\end{aligned} \Bigl\}
\label{eq:corr_pairs}
\end{equation}}
where $\tau_1$ denotes a minimum quality threshold on $y^{+}$ that avoids mistaking capability-limited instances for optimal reasoning effort; $\tau_2$ denotes a maximum threshold on $y^{-}$ that \bz{keeps the rejected trajectory a clear reasoning failure rather than a marginally weaker attempt;} and $\tau_3$ enforces a minimum score difference between $y^{+}$ and $y^{-}$, ensuring the pair provides a discriminative signal for learning both the reasoning content and the effort required. \lbz{Moreover, when multiple trajectories share the highest score, we select the shortest trace as $y^+$, \ric{since reaching the same outcome with less tokens is preferable}. This preference for shorter traces remains implicit within correctness pairs.}

\paragraph{Budget-Aware Pair Selection:}
\lbz{While correctness pairs reflect the appropriate reasoning effort only implicitly, we explicitly penalise the overthinking behaviour, by constructing efficiency pairs that contrast the shortest and longest traces sharing the highest score:
{\footnotesize
\begin{equation}
\mathcal{P}_{\text{E}}
= \bigl\{ (y^+, y^{\ell}) \;\big|\;
\text{Score}(y^{\ell}) = \text{Score}(y^+) \ge \tau_1,\;\\
l^{\ell} \ge \rho\, l^+
\bigr\}
\label{eq:eff_pairs}
\end{equation}
}
where the ratio $\rho$ ensures the length contrast is substantial rather than sampling noise. 
Since both traces obtain the same score, the additional reasoning in $y^{\ell}$ indicates no performance gain; these pairs therefore directly penalise redundant reasoning on instances the model already solves.
}

\lbz{Consequently, the final preference \ric{pair} corpus 
$\mathcal{P}_{\text{C+E}} = \mathcal{P}_{\text{C}} \cup \mathcal{P}_{\text{E}}$ encodes the \bz{instance-level} reasoning budget implicitly in the data. Each pair contrasts the chosen and rejected responses in reasoning content and effort, jointly covering effectiveness and efficiency, \bz{and serves as the training signal for aligning the model.}}

\subsection{Process-Bounded Masked DPO}
\looseness -1 \lbz{The preference signal in $\mathcal{P}_{\text{C+E}}$ resides in the reasoning. }We therefore fine-tune the reasoning model using DPO~\cite{rafailov2023dpo}, which directly optimizes pairwise preferences.
Given an input $I$ and a preference pair $(y^+, y^-)$, standard DPO increases the likelihood margin of $y^+$ over $y^-$ relative to a reference model $\pi_\text{ref}$, \lbz{where every output token contributes equally to the margin.}
However, 
this uniform weighting mixes two distinct signals in UIE: differences in reasoning and differences in the structured answer. 
The latter are largely dominated by shared schema tokens and therefore provide little informative contrast between $y^+$ and $y^-$\bz{~\cite{fodeh2026tab}}. 
\lbz{Furthermore, answers differ only in text spans copied from the input sentence, preference over them rewards imitating the span choices of the training corpus rather than the reasoning behind them, a signal that does not transfer to unseen schemas.
Since the margin aggregates all tokens into a single objective, this answer-side signal cannot be separated from the reasoning contrast within the loss.}
To restrict optimization exclusively to the reasoning strategy, we introduce a new token-level Process-Bounded Masking function $M(y) \in \{0, 1\}^{|y|}$: 
\begin{equation}
M(y)_k = \begin{cases} 1, & \text{if } y_k \in t \\ 0, & \text{if } y_k \in a \end{cases}
\end{equation}
The masked log-likelihood of $y$ under a policy $\pi$ sums token-level log-probabilities at unmasked positions:
\begin{equation}
\ell_\pi(y)
= \sum_{k=1}^{|y|}
M(y)_k \, \log \pi(y_k \mid y_{<k}, I).
\end{equation}
We then substitute this masked log-likelihood into the standard DPO objective, and letting $h(y)$ denote the masked log-likelihood ratio between the policy $\pi_\theta$ and the reference $\pi_{\text{ref}}$: 
\begin{equation}
h(y) = \ell_{\pi_\theta}(y) - \ell_{\pi_{\text{ref}}}(y).
\end{equation}
The final loss is then defined as:
\begin{equation}
\mathcal{L}(\theta) = - \mathbb{E}_{(y^+, y^-) \sim \mathcal{P}}
\big[ \log \sigma \big( \beta \, h(y^+) - \beta \, h(y^-) \big) \big]
\label{eq:loss}
\end{equation}
where $\sigma$ is the logistic function and $\beta$ is a scaling hyper-parameter controlling the distance from the reference policy.

\subsection{Adaptive Zero-shot Inference}

\lbz{The trained model $\pi_\theta$ is directly deployed on unseen tasks without further adaptation, relying on the reasoning ability established through two steps. 
We first align reasoning effort with instance difficulty by contrasting reasoning content and depth within each instance through Eqs.~\ref{eq:corr_pairs} and~\ref{eq:eff_pairs}. We then train the reference policy $\pi_{\text{ref}}$ into $\pi_\theta$ by minimising Eq.~\ref{eq:loss}, which excludes answer tokens tied to the training corpus from optimization: the model learns preferences over how it reasons given a schema, rather than how it reproduces training-specific outputs. We hypothesize that this adaptive reasoning behaviour will better transfer to zero-shot settings.}
At inference time, given a context $I = (x, s)$ with an unseen schema $s$, the model generates a reasoning trace and the extraction result in a single pass:
\begin{equation}
y = (t, a) \sim \pi_\theta(\cdot \mid I),
\end{equation}

\noindent \lbz{without any pre-specified reasoning budget; the model determines its reasoning depth from the input itself.}
As such, it is expected to produce concise thinking traces on simple unseen tasks \lbz{without sacrificing
extraction quality}, achieving effectiveness and efficiency \ric{gains simultaneously}.

\section{Experimental Setup}

\paragraph{Training Datasets:} We adopt the GoLLIE~\cite{gollie} training split as the source of our training data, denoted by $\mathcal{D}_{\text{inst}}$, and recast each instance into the task format described in the Appendix (available in our code repository). 
\bz{Due to computational constraints,} we sample $N=8$ \ric{traces generated per instance in $\mathcal{D}_{\text{inst}}$} with a \ric{maximum trace length} of $L=1024$ tokens. We then construct the preference corpus using the criteria defined in Eqs.~\ref{eq:corr_pairs} and~\ref{eq:eff_pairs}, with $\tau_1=0.7$ \ric{(chosen traces must have quality higher than this)}, $\tau_2=0.4$ \ric{(rejected traces must have quality lower than this)}, $\tau_3=0.3$ \ric{(a chosen and rejected trace in a pair must have a quality difference of at least this much)}, and $\rho=1.5$ \ric{(for efficiency pairs, traces in a pair must differ in length by at least this ratio)}, yielding 69{,}607 correctness and 52{,}573 efficiency pairs. 
\bz{These thresholds yield comparable results within their plausible ranges, and detailed settings are reported in the Appendix.}
Table~\ref{tab:pref_pairs} summarises the composition of $\mathcal{P}_{\text{C+E}}$ and highlights task-dependent reasoning demands \bz{across 14 datasets}. \bz{Among} NER datasets, correctness pairs more often prefer the shorter trace and efficiency pairs are more common. 
In contrast, EAE datasets tend to prefer longer traces: correctness pairs rarely favour the shorter trace, and efficiency pairs are almost absent.

\paragraph{Test Datasets:} To enable more comprehensive zero-shot evaluation on tasks that are not seen during training, we adopt the extended benchmark introduced in~\citet{ecai}, which augments the GoLLIE test set with additional unseen datasets.

\begin{table}[t]
\centering
\footnotesize
\setlength{\tabcolsep}{1pt}
\begin{tabular}{lrrc}
\toprule
\textbf{Dataset} & \textbf{$\mathcal{P}_{\text{C}}$} & \textbf{$\mathcal{P}_{\text{E}}$} & \textbf{\%$ l^+\!<\!l^-$} \\
\midrule
OntoNotes5$_{\mathrm{NER}}$\scalebox{0.5}{~\cite{ontonotes5}} & 12{,}407 & 6{,}875 & 63.5 \\
ACE05$_{\mathrm{NER}}$\scalebox{0.5}{~\cite{ace2005}} & 5{,}794 & 6{,}247 & 58.4 \\
ACE05$_{\mathrm{RE}}$\scalebox{0.5}{~\cite{ace2005}} & 12{,}152 & 8{,}352 & 58.1 \\
ACE05$_{\mathrm{VER}}$\scalebox{0.5}{~\cite{ace2005}} & 10{,}966 & 12{,}154 & 81.6 \\
ACE05$_{\mathrm{EE}}$\scalebox{0.5}{~\cite{ace2005}} & 10{,}296 & 11{,}204 & 71.1 \\
ACE05$_{\mathrm{EAE}}$\scalebox{0.5}{~\cite{ace2005}} & 813 & 3 & 10.1 \\
ACE05$_{\mathrm{RC}}$\scalebox{0.5}{~\cite{ace2005}} & 2{,}094 & 936 & 18.5 \\
BC5CDR$_{\mathrm{NER}}$\scalebox{0.5}{~\cite{bc5cdr}} & 1{,}466 & 875 & 52.3 \\
CoNLL03$_{\mathrm{NER}}$\scalebox{0.5}{~\cite{conll2003}} & 3{,}713 & 2{,}143 & 44.0 \\
DIANN$_{\mathrm{NER}}$\scalebox{0.5}{~\cite{diann}} & 2{,}174 & 1{,}847 & 73.9 \\
NCBIDisease$_{\mathrm{NER}}$\scalebox{0.5}{~\cite{ncbidisease}} & 2{,}566 & 1{,}237 & 61.3 \\
RAMS$_{\mathrm{EAE}}$\scalebox{0.5}{~\cite{rams}} & 1{,}144 & 0 & 9.8 \\
TACRED$_{\mathrm{SF}}$\scalebox{0.5}{~\cite{tacred}} & 2{,}392 & 155 & 17.2 \\
WNUT17$_{\mathrm{NER}}$\scalebox{0.5}{~\cite{wnut2017}} & 1{,}630 & 545 & 49.0 \\
\midrule
\textbf{Total} & \textbf{69{,}607} & \textbf{52{,}573} &  --\\
\bottomrule
\end{tabular}
\caption{Preference pair counts for $\mathcal{P}_{\text{C}}$ (correctness) and $\mathcal{P}_{\text{E}}$ (efficiency). 
\%$l^+\!<\!l^-$ is the share of $\mathcal{P}_{\text{C}}$ whose chosen trace is shorter than the rejected one.}
\label{tab:pref_pairs}
\vspace{-3mm}
\end{table}

\paragraph{Baselines:} 

\begin{itemize}
    \item \textbf{Existing UIE Method.} \bz{TA-MoELoRA~\cite{ecai} is a state-of-the-art task-aware Mixture-of-Experts architecture initialized from CodeLlama-7B~\cite{codellama} and trained with SFT on $\mathcal{D}_{\text{inst}}$. We report its reproduced results on the same zero-shot benchmark. Other UIE baselines are compared in the Appendix due to space constraints.}
    \item \textbf{Direct Inference.} Qwen3-VL-8B~\cite{qwen3vl} is applied directly to zero-shot UIE without fine-tuning. Although designed for vision-language tasks, Qwen3-VL offers a native thinking mode with more effective capabilities in text tasks than its text-only counterpart. \bz{We assess both} its \textit{Instruct} and \bz{reasoning-enhanced \textit{Thinking} variants to establish a baseline for }instruction-following versus explicit reasoning within the same model family.
    \item \textbf{SFT.} The Qwen3 \bz{\textit{Thinking}} is fine-tuned on $\mathcal{C}_{C+E}$, the chosen responses ($y^+$) extracted from the preference pairs in $\mathcal{P}_{\text{C+E}}$, to assess the contribution of synthetic supervised traces alone, without pairwise preference learning.
    \item \textbf{DPO.} The Qwen3 \bz{\textit{Thinking}} is optimized on $\mathcal{P}_{\text{C+E}}$ with the standard DPO, \bz{where sequence-level log-likelihood losses are computed across all tokens.}
    \item \textbf{Masked DPO (SAMPO).} The Qwen3 \bz{\textit{Thinking}} is optimized on $\mathcal{P}_{\text{C+E}}$ with our proposed Process-Bounded Mask DPO, restricting optimization to the thinking tokens.
\end{itemize}

\paragraph{Implementation Details:}
All models are tuned using LoRA with rank 64 and alpha 128, together with cosine decay scheduling and 5\% warmup, \bz{and an effective batch size of 48.} Preference-based training uses two epochs with a learning rate of $5 \times 10^{-7}$ and $\beta=0.05$, while SFT uses three epochs with a learning rate of $2 \times 10^{-5}$. \bz{All experiments use a fixed random seed of 42. }

\paragraph{Metrics:}
To ensure a fair comparison, we evaluate extraction performance using the micro $F_1$ score, consistent with the original baseline. For RE, since the golden entity pairs are pre-given, we focus on the correctness of the predicted relation type without restricting their original entity positions. \lbz{For reasoning cost, we report the average number of thinking tokens per instance, counted as all generated tokens until the final structured answer, including any content generated after the end-of-thinking token, as some models continue reasoning beyond it \bz{(illustrated in Appendix)}.}

\section{Results and Discussion}
We evaluate our proposed framework for zero-shot UIE, 
investigating the following research questions:

\noindent\textbf{RQ1:} How do explicit reasoning models compare against standard instruction-following models in zero-shot UIE?

\noindent\textbf{RQ2:} How effectively does SAMPO enable generalization to zero-shot UIE?

\noindent\textbf{RQ3:}  How do the devised budget-aware preference alignment and masked DPO affect the performance of SAMPO?

\noindent\textbf{RQ4:} How does SAMPO adapt its reasoning behaviour across zero-shot UIE instances?

\begin{table}[!t]
\centering
\scriptsize
\setlength{\tabcolsep}{2pt}
\resizebox{\columnwidth}{!}{
\begin{tabular}{l c c cccc}
\toprule
& CodeLlama & \multicolumn{5}{c}{Qwen3-VL-8B} \\
\cmidrule(lr){2-2} \cmidrule(lr){3-7}
& Instruct & Instruct & \multicolumn{4}{c}{Thinking} \\
\cmidrule(lr){4-7}
Train data & $\mathcal{D_{\text{inst}}}$ & -- & -- & $\mathcal{C}_{C+E}$ & \multicolumn{2}{c}{$\mathcal{P}_{\text{C+E}}$} \\
\cmidrule(lr){5-5} \cmidrule(lr){6-7}
Training & TA-MoE & -- & -- & SFT & DPO & SAMPO \\
\midrule
\multicolumn{7}{c}{\textit{NER}} \\
\midrule
BroadTwitter\scalebox{0.7}{~\cite{broadtwitter}} & 50.2 & 65.4 & 64.5 & \textbf{66.6} & 29.6 & 64.1 \\
HarveyNER\scalebox{0.7}{~\cite{harveyner}} & 36.7 & 37.6 & 30.3 & 37.7 & 26.1 & \textbf{40.5} \\
CrossNER-AI\scalebox{0.7}{~\cite{crossner}} & 57.0 & 57.8 & 63.7 & 63.1 & 35.6 & \textbf{65.9} \\
CrossNER-Lit.\scalebox{0.7}{~\cite{crossner}} & 67.5 & 62.9 & 68.7 & 68.3 & 53.8 & \textbf{70.0} \\
CrossNER-Music\scalebox{0.7}{~\cite{crossner}} & 72.7 & 71.2 & 75.9 & \textbf{76.6} & 66.8 & 76.5 \\
CrossNER-Pol.\scalebox{0.7}{~\cite{crossner}} & 58.6 & 65.5 & 73.9 & 74.3 & 61.8 & \textbf{74.9} \\
CrossNER-Sci.\scalebox{0.7}{~\cite{crossner}} & 52.0 & 66.2 & 71.1 & 71.3 & 52.4 & \textbf{72.7${^\dag}$} \\
FabNER\scalebox{0.7}{~\cite{fabner}} & 25.3 & 25.1 & 29.8 & 29.2 & 9.2 & \textbf{31.0${^\ast}$} \\
MIT-Movie\scalebox{0.7}{~\cite{mit_movie_restaurants}} & 64.7 & 67.2 & 75.2 & 75.0 & 42.6 & \textbf{75.6} \\
MIT-Restaurant\scalebox{0.7}{~\cite{mit_movie_restaurants}} & 52.6 & 62.5 & 68.4 & 68.3 & 36.0 & \textbf{69.2} \\
E3C\scalebox{0.7}{~\cite{e3c}} & \textbf{62.7} & 46.3 & 40.1 & 49.4 & 32.5 & 54.0 \\
MultiNERD\scalebox{0.7}{~\cite{multinerd}} & 77.2 & 71.2 & 78.6 & 79.0 & 43.5 & \textbf{79.9$^{\dag\ast}$} \\
WikiEvents\scalebox{0.7}{~\cite{wikievents}} & \textbf{75.3} & 29.5 & 39.4 & 40.0 & 29.2 & 39.6 \\
\midrule
\textbf{Avg.\ (NER)} & 57.9 & 56.0 & 60.0 & 61.4 & 39.9 & \textbf{62.6} \\
\midrule
Avg.\ (NER) Thinking Tokens & -- & -- & 995.2 & 975.1 & 800.7 & \textbf{705.4} \\
\midrule
\multicolumn{7}{c}{\textit{RE}} \\
\midrule
GIDS\scalebox{0.7}{~\cite{gids}} & \textbf{79.8} & 59.9 & 79.4 & 76.3 & 69.3 & 78.5${^\ast}$ \\
KBP37\scalebox{0.7}{~\cite{kbp37}} & 35.6 & 29.9 & 48.1 & 48.7${^\dag}$ & 40.1 & \textbf{49.7$^{\dag\ast}$} \\
NYT11\scalebox{0.7}{~\cite{nyt11hrl}} & 30.8 & 27.3 & 47.0 & 50.8 & 48.0 & \textbf{51.6} \\
SemEval\scalebox{0.7}{~\cite{semeval}} & 39.2 & 54.6 & 73.1 & 72.8 & 73.3 & \textbf{74.1${^\ast}$} \\
CoNLL04\scalebox{0.7}{~\cite{conll04}} & 59.6 & 75.2 & \textbf{84.4} & 80.7 & 70.7 & 82.7${^\ast}$ \\
ADECorpus\scalebox{0.7}{~\cite{adecorpus}} & 86.5 & 93.4 & \textbf{93.7} & 91.1 & 90.3 & 93.3${^\ast}$ \\
SciERC\scalebox{0.7}{~\cite{scierc}} & 20.8 & 52.2 & 55.5 & 56.6 & 54.2 & \textbf{59.6$^{\dag\ast}$} \\
\midrule
\textbf{Avg.\ (RE)} & 50.3 & 56.1 & 68.7 & 68.1 & 63.7 & \textbf{69.9} \\
\midrule
Avg.\ (RE) Thinking Tokens & -- & -- & 1060.1 & 1101.7 & 913.6 & \textbf{765.9} \\
\midrule
\multicolumn{7}{c}{\textit{EE}} \\
\midrule
WikiEvent\scalebox{0.7}{~\cite{wikievents}} & \textbf{41.9} & 32.0 & 36.0 & 40.6 & 34.8 & 35.3 \\
CASIE\scalebox{0.7}{~\cite{casie}} & 68.0 & 69.7 & \textbf{75.7} & 69.8 & 19.1 & 66.6 \\
PHEE\scalebox{0.7}{~\cite{phee}} & 70.3 & 79.5 & \textbf{87.0} & 85.8 & 26.6 & 85.2 \\
\midrule
\textbf{Avg.\ (EE)} & 60.1 & 60.4 & \textbf{66.2} & 65.4 & 26.9 & 62.4 \\
\midrule
Avg.\ (EE) Thinking Tokens & -- & -- & 1001.2 & 991.4 & 723 & \textbf{642.9} \\
\midrule
\multicolumn{7}{c}{\textit{EAE}} \\
\midrule
WikiEvents\scalebox{0.7}{~\cite{wikievents}} & \textbf{46.7} & 27.1 & 26.7 & 29.0 & 30.1 & 29.2 \\
CASIE\scalebox{0.7}{~\cite{casie}} & 47.7 & 41.0 & 50.5 & 50.6${^\dag}$ & \textbf{53.6} & 53.1$^{\dag\ast}$ \\
PHEE\scalebox{0.7}{~\cite{phee}} & 67.1 & 71.1 & 70.1 & 71.0 & \textbf{79.4} & 78.5$^{\dag\ast}$ \\
\midrule
\textbf{Avg.\ (EAE)} & 53.8 & 46.4 & 49.1 & 50.2 & \textbf{54.4} & 53.6 \\
\midrule
Avg.\ (EAE) Thinking Tokens & -- & -- & 1123.8 & 1122.4 & 1128.7 & \textbf{1104.1} \\
\midrule
\textbf{Overall Avg.} & 55.6 & 55.4 & 61.8 & 62.4$^{\dag}$ & 46.5 & \textbf{63.5$^{\dag\ast}$} \\
\midrule
Overall Avg.\ Thinking Tokens & -- & -- & 1028.2 & 1028.1 & 860 & \textbf{760.5} \\
\bottomrule
\end{tabular}}
\caption{Zero-shot UIE results (F1, \%) and reasoning length (average thinking tokens) grouped by task type. Best performance per row in bold; for thinking tokens, the lowest (most efficient) value is in bold. $\dag$ / $\ast$ denote significant improvements over Direct Thinking / SFT ($p < 0.05$; paired t-test over test instances per dataset, and paired bootstrap over test instances for Overall Avg). TA-MoE: TA-MoELoRA fine-tuned on CodeLlama.}
\label{tab:main_results}
\vspace{-3mm}
\end{table}

\subsection{RQ1: Effect of Explicit Reasoning}

\bz{To examine the contribution of explicit reasoning to zero-shot UIE, we compare the \textit{Instruct} and \textit{Thinking} variants of the same Qwen3 backbone under direct inference, alongside TA-MoELoRA (Table~\ref{tab:main_results}, first three columns). Qwen3 \textit{Thinking} variant (column 3) achieves the best overall $F_1$ of 61.8\%, a 6.2\% improvement over the best non-reasoning model, TA-MoELoRA (55.6\%, column 1).} This performance boost is consistent across three of the four extraction subtasks, with the largest gains in RE, where it surpasses the base Qwen3 \textit{Instruct} model by 12.6\% (68.7\% vs.\ 56.1\%). These results indicate that explicit reasoning is a broadly effective way to strengthen UIE performance on unseen tasks by guiding models through intermediate decision steps, especially for relational tasks where the extraction involves more compound decisions than recognising a single span.
TA-MoELoRA and Qwen3 \textit{Instruct} variant \bz{(columns 1--2)} achieve competitive overall \bz{average} $F_1$ scores (55.6\% vs. 55.4\%), yet their performance profiles differ distinctly. Notably, Qwen3 \textit{Instruct} outperforms TA-MoELoRA only on RE tasks (56.1\% vs.\ 50.3\%), a pattern traced to \bz{the underlying training corpus, heavily skewed toward NER} (Table~\ref{tab:pref_pairs}), which provides less exposure to diverse RE patterns; \bz{a similar observation is reported by ~\citet{ecai}.} Conversely, on WikiEvents, the fine-tuned baseline achieves the best scores across all subtasks, \bz{where it also outperforms the \textit{Thinking} variant.} Here, schema-guided fine-tuning aligns the model to the dataset’s span-based annotation conventions, especially in recognizing pronouns and common nouns (e.g., members, military) as valid targets~\cite{ace2005, wikievents}. \bz{The Qwen3 variants, lacking this exposure, compensate for this loss on other datasets through a stronger backbone~\cite{yang2025qwen3}.}

\textbf{To answer RQ1: } \bz{we can conclude that incorporating} explicit reasoning \bz{into zero-shot UIE} outperforms instruction-following alone, surpassing even the schema-guided fine-tuned baseline without any training. It therefore provides an effective way to strengthen UIE performance in low-resource settings, with consistent gains across three subtasks.

\subsection{RQ2: SAMPO Performance} 

\looseness -1 While direct inference with the \textit{Thinking} variant delivers strong zero-shot results, we investigate whether \bz{fine-tuning via Budget-aware Alignment further improves extraction quality while reducing the reasoning cost. Specifically, we compare SAMPO against direct reasoning, SFT, and standard DPO (Table~\ref{tab:main_results}, columns 3-6).} 
As shown in Table~\ref{tab:main_results}, SFT (column 4) on the chosen responses raises the overall $F_1$ marginally from 61.8\% to 62.4\%, while leaving the reasoning length unchanged (1028.1 vs. 1028.2 tokens) and exhibiting similar reasoning patterns across task types. This suggests that imitating successful traces mainly transfers their content, but fails to capture any signal about how much reasoning each instance requires. When applying DPO on preference pairs (column 5), performance collapses to 46.5\%, underperforming the direct-thinking variant on three of the four subtasks, and inspection of its outputs shows that a large fraction of predictions are empty lists. 
We analyse this failure mode in detail in RQ3. In contrast, SAMPO (column 6) achieves the best overall performance at 63.5\%, outperforming both direct reasoning and SFT in three out of four task groups, while reducing the average reasoning token cost by 26\% (760.5 vs.\ 1028.2 tokens). On NER, RE, and EAE, SAMPO improves effectiveness over direct inference by 2.6\%, 1.2\%, and 4.5\%, respectively, while at the same time compressing reasoning cost by 29\%, 28\%, and 2\%. 
Notably, this reduction is task-conditioned. \bz{As shown in Table~\ref{tab:main_results}, SAMPO preserves nearly the full reasoning budget on EAE (1104.1 vs.\ 1123.8 tokens), where longer traces are also favoured in the preference corpus (Table~\ref{tab:pref_pairs}),}  
whereas NER sees the largest reduction in reasoning length. In contrast, EE exhibits a performance decline that is driven primarily by the CASIE dataset, where all fine-tuned variants struggle to match the direct-thinking baseline. This drop may be attributed to the single-source nature of the EE training data, where relying only on ACE05 dataset leads to negative transfer in the specialized cybersecurity domain.

\textbf{To answer RQ2: }\bz{our devised masked DPO, along with budget‑aware preference alignment, enables adaptive thinking that outperforms} direct reasoning and \bz{the compared tuning strategies, while significantly reducing reasoning lengths.}

\subsection{RQ3: Ablation Study of the Proposed Components}

\begin{figure}[!t]
  \centering
  \includegraphics[width=0.79\columnwidth]{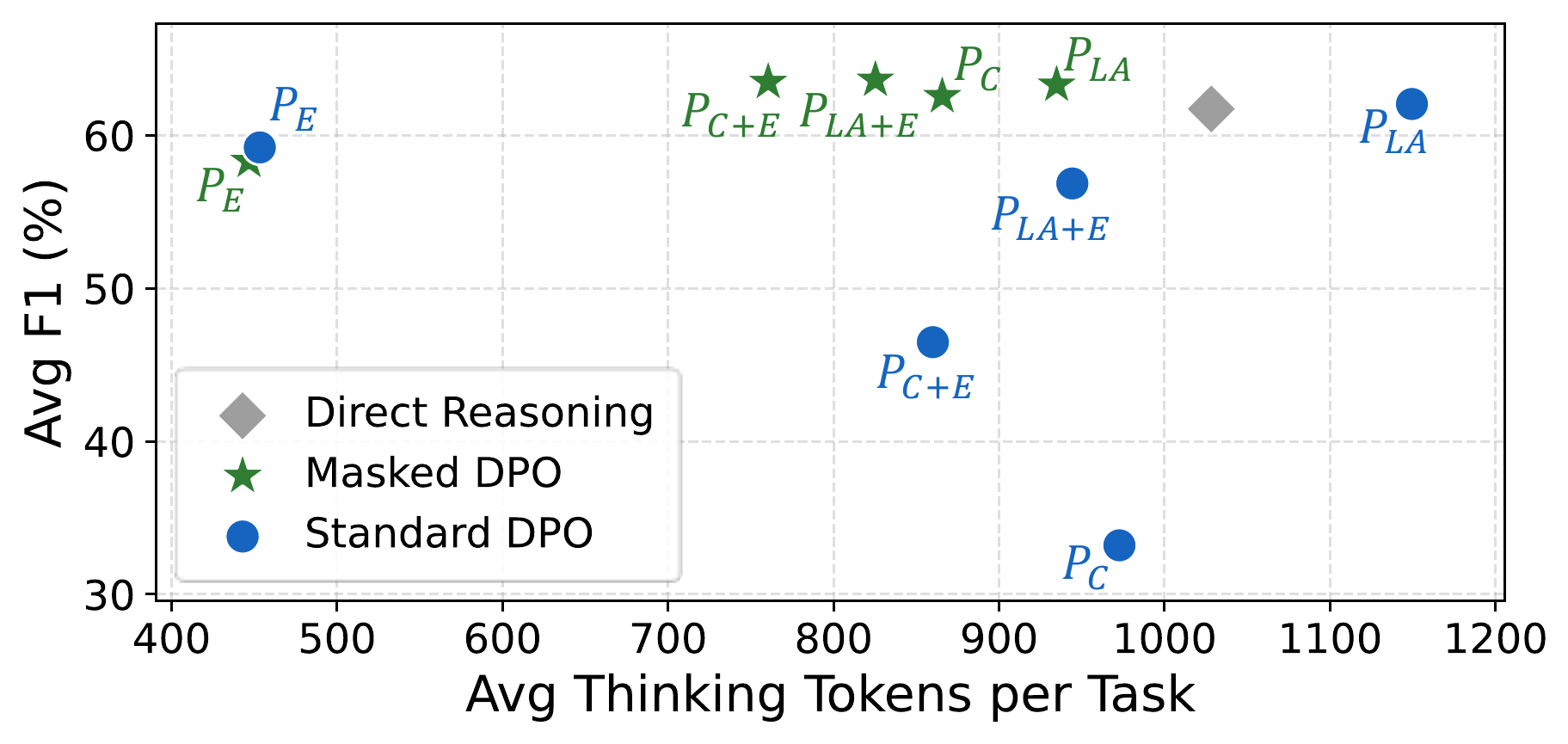}
  \caption{Effectiveness versus efficiency across different alignment configurations on the zero-shot benchmark (green: process-bounded mask DPO; blue: standard DPO)}
  \label{fig:pareto_scatter}
\end{figure}

\ric{We next} investigate how different preference-alignment configurations, trained with Process-bounded Masked DPO, affect SAMPO's extraction performance.
Figure~\ref{fig:pareto_scatter} presents the result of these aligned strategies on a two-dimensional plane, where the X-axis shows average thinking tokens (reasoning efficiency) and the Y-axis shows average $F_1$ score (extraction effectiveness). \ric{SAMPO's normal training is denoted $\mathcal{P}_{\text{C+E}}$.}
$\mathcal{P}_{\text{LA}}$ \lbz{denotes a length-agnostic variant of $\mathcal{P}_{\text{C}}$, constructed by randomly selecting a response from the top-scoring candidates without any length-based filtering, and $\mathcal{P}_{\text{LA+E}}$ combines it with the efficiency pairs.}
As shown, the baseline Direct Inference suffers from the heaviest reasoning overhead,\lbz{ with its thinking tokens around the generation budget $L=1024$.} When introducing budget-aware preference learning \lbz{under the masked objective (green)}, \bz{all five configurations} reduce token usage, \lbz{and \bz{all but $\mathcal{P}_{\text{E}}$} also improve} overall performance. Among the correctness-driven pairs, the model trained on $\mathcal{P}_{\text{LA}}$ achieves a slightly higher overall $F_1$ score but still requires over 900 tokens, in contrast to $\mathcal{P}_{\text{C}}$. On the other hand, optimizing for efficiency alone via $\mathcal{P}_{\text{E}}$ drastically reduces the token cost to 453, but severely harms effectiveness, dropping the $F_1$ score below 59\% due to the insufficient reasoning depth. Notably, SAMPO ($\mathcal{P}_{\text{C+E}}$) bridges this gap by jointly-optimizing both dimensions: it compresses the reasoning budget to approximately 760 tokens while also achieving the best overall performance, slightly outperforming $\mathcal{P}_{\text{LA}}$ by 0.2\%. \lbz{The comparison with $\mathcal{P}_{\text{LA+E}}$ further isolates the value of the shortest-trace selection in Eq.~\ref{eq:corr_pairs}. It performs comparably to $\mathcal{P}_{\text{C+E}}$ but requires notably more tokens, as its correctness pairs no longer carry the implicit budget preference that the shortest-trace selection encodes in $\mathcal{P}_C$.}

The full-sequence counterparts (blue) isolate the specific contribution of our Process-Bounded Mask objective. Trained on the same corpora but with the preference margin computed over the entire output, \lbz{only $\mathcal{P}_{\text{E}}$ remains close to its masked counterpart. $\mathcal{P}_{\text{LA}}$ preserves comparable effectiveness yet consumes the most thinking tokens of all configurations, exceeding the generation budget $L$, as it continues to reason in the answer. The shortest-trace selection of $\mathcal{P}_{\text{C}}$ suffers the deepest degradation (33.2\%), where the collapsed model still generates long reasoning traces yet predominantly returns empty extractions. This behaviour might be attributed to the composition of the corpus $\mathcal{P}_{\text{C}}$ (Table~\ref{tab:pref_pairs}), where the share of pairs preferring the shorter trace varies across tasks, dominating in NER and EE while reversing in EAE and the relation-only setting of RE, where the longer trace is favoured. Under the full-sequence objective, performance follows this distribution, collapsing on the tasks that supply the short-preference signal while even improving on EAE, as shown in Table~\ref{tab:main_results}. The full corpus $\mathcal{P}_{\text{C+E}}$, dominated by the same signal,
drops to 46.5\% with the same empty-output degeneration, as reported in RQ2. $\mathcal{P}_{\text{LA+E}}$ removes the shortest-trace selection and no longer collapses, yet still degrades to 56.9\%, although $\mathcal{P}_{\text{LA}}$ and $\mathcal{P}_{\text{E}}$ each remain stable individually. This suggests conflicting signals on the answer tokens: correctness pairs \bz{update} answer tokens directionally, whereas efficiency pairs, which share nearly identical answers, reward and penalise the same answer tokens simultaneously.}
In contrast, the masked DPO objective (green) \lbz{remains stable under all configurations, with each corpus matching or outperforming its full-sequence counterpart in effectiveness while using fewer tokens.} By restricting optimization to the reasoning trajectories, it allows both pair types to contribute without conflict and yields reasoning that is effective and efficient.

\textbf{To answer RQ3:} \bz{our proposed }budget-aware alignment needs both correctness and efficiency signals, and process‑bounded masking enables joint optimization over these two dimensions.

\subsection{RQ4: Analysis of Adaptive Thinking Behavior}
\begin{figure}[!t]
  \centering
  \includegraphics[width=0.95\columnwidth]{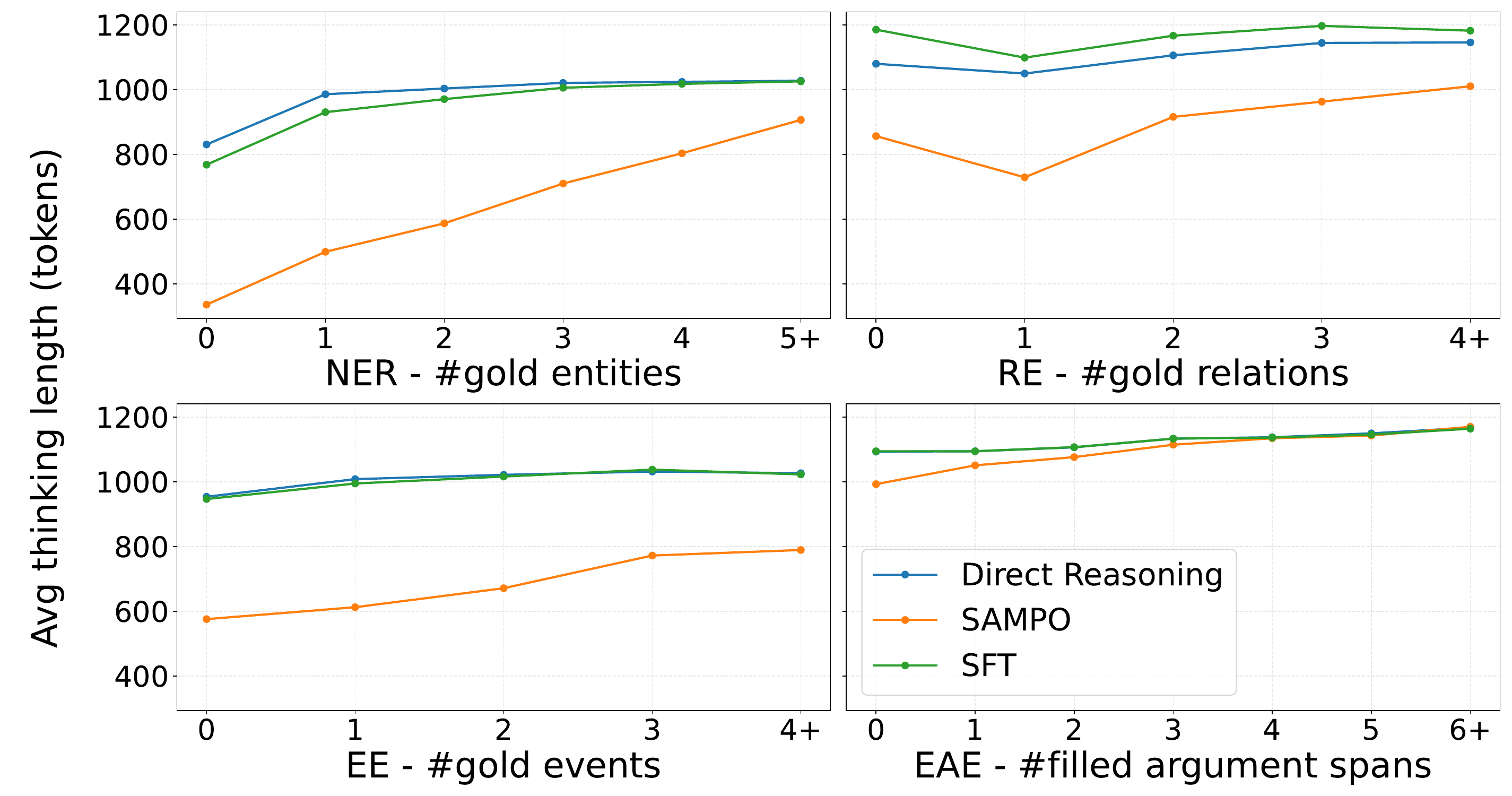}
  \caption{Average thinking length (tokens) of different variants across varying instance complexities}
  \label{fig:complexity_length}
\end{figure}

To examine how SAMPO dynamically adjusts its thinking effort across instances of varying difficulty, we divide instances into discrete bins based on their number of ground-truth labels, \bz{shown along the x-axis of Figure~\ref{fig:complexity_length}} as a proxy for instance complexity~\cite{liu2024beyond}. The figure presents the average thinking token length within each bin, comparing SAMPO against Direct Reasoning and SFT. 
First, the direct reasoning and SFT variants \lbz{vary only mildly with instance complexity, \bz{maintaining close} or even beyond the generation budget $L$ on most bins, as their reasoning partially continues in the answer, with even SFT consuming more tokens on RE.}
This suggests that, although SFT is trained to mimic chosen trajectories, it fails to generalize dynamic adjustments of reasoning effort to instance complexity on unseen inputs and instead behaves similarly to direct reasoning at test time. In contrast, SAMPO shows a clear complexity‑aware pattern in how its thinking tokens distribute across tasks and instance difficulty. Across tasks, its thinking tokens follow distinct distributions: for NER, token costs span a broad range, from heavily shortened traces on easy instances to near‑\bz{full} lengths on harder ones. But in theoretically harder EAE settings, they mostly remain near the high‑budget, \lbz{even matching the baselines on the most complex bins.} Adaptation in thinking length is \bz{therefore} largely concentrated on the easier tasks. Within each task, its average thinking length consistently increases as instance complexity grows, with a single exception in RE where sentences annotated with no relations require more tokens than those with a single relation. This indicates that zero‑relation instances are not necessarily the simplest, as \bz{extraction models }still need to reason about whether the given entity pair is related rather than extracting spans.

\textbf{To answer RQ4: }SAMPO successfully learns a complexity‑aware reasoning strategy that allocates thinking tokens in line with instance difficulty.

\section{Conclusions}

In this paper, we introduced SAMPO, a self-adaptive reasoning framework for UIE that leverages budget-aware preference alignment and a process-bounded masked objective to adapt its reasoning effort to instance-level complexity. 
\refi{Across} 26 unseen UIE datasets, SAMPO outperforms state-of-the-art instruction‑tuned models and fine‑tuned reasoning baselines, \refi{while using 26\% fewer thinking tokens}. Our analysis \refi{shows} that restricting preference optimization to \refi{the reasoning steps enables effective joint training on correctness and efficiency pairs, improving both accuracy and efficiency. These gains make reasoning-based UIE more practical in settings where an extraction model is called millions of times, such as building real-world knowledge graphs from large document collections.}

\vspace{2mm} \noindent \section*{Acknowledgments} This work has been supported by the CLIMINVEST project, funded by the European Union through the Horizon Europe programme under grant agreement No.~101212947.

\bibliography{aaai2027}

\clearpage
\appendix

\section{Task Formatting}
\begin{figure}[htbp]
  \centering
  \includegraphics[width=\columnwidth]{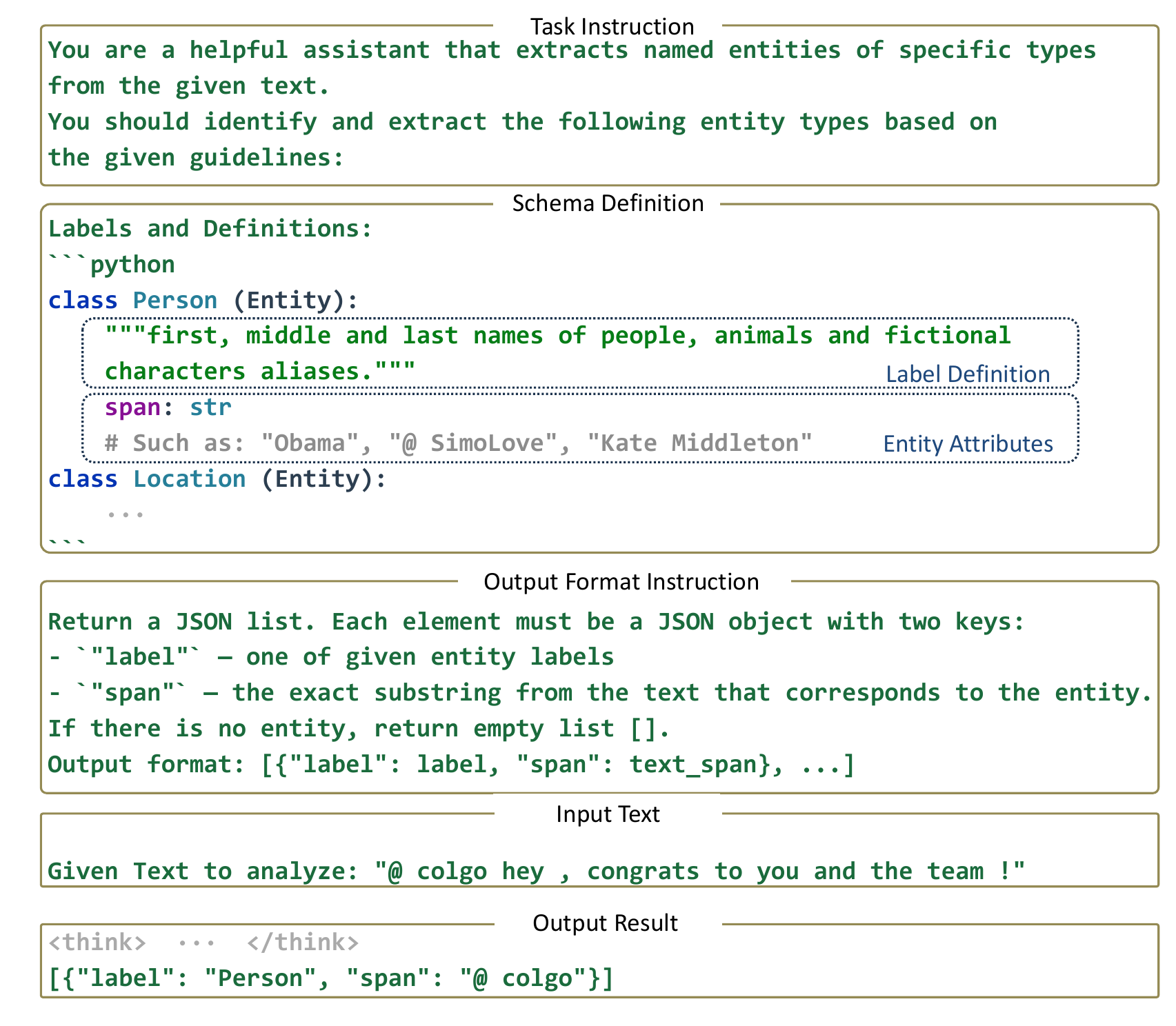}
  \caption{An example of NER prompt format}
  \label{fig:prompt}
\end{figure}

The task instruction specifies the extraction target, indicating which task to perform on the given text. Following~\citet{gollie}, we represent each task schema as Python-style class definitions with docstring annotations that describe the target label space and its semantics. The output format instruction specifies that the extraction should be returned as a JSON list, consistent with the output conventions of reasoning models; for instance, in named entity recognition, each extracted element is a JSON object with a label and a span field, such as \{"label": "Person", "span": "@colgo"\}, as shown in Figure~\ref{fig:prompt}.

\section{Hyperparameter Study}

\javier{We examine }
the sensitivity of \javier{our} SAMPO \javier{framework to the different hyperparameters} 
used in preference pair construction: \javier{the thresholds used for selecting or excluding preference pairs. Specifically, we explore the effect of changing the minimum $F_1$ score for chosen traces ($\tau_1$) and the maximum $F_1$ score for rejected traces ($\tau_2$). To test this, we fix the value of one of these two hyperparameters, while we vary the other within a reasonable range that keeps its intended meaning: we vary each value in the $\pm0.1$ range. We leave $\tau_3$ and $\rho$ out of the comparison due to the computational costs of training each configuration.}

\begin{figure}[htbp]
\centering
\includegraphics[width=\columnwidth]{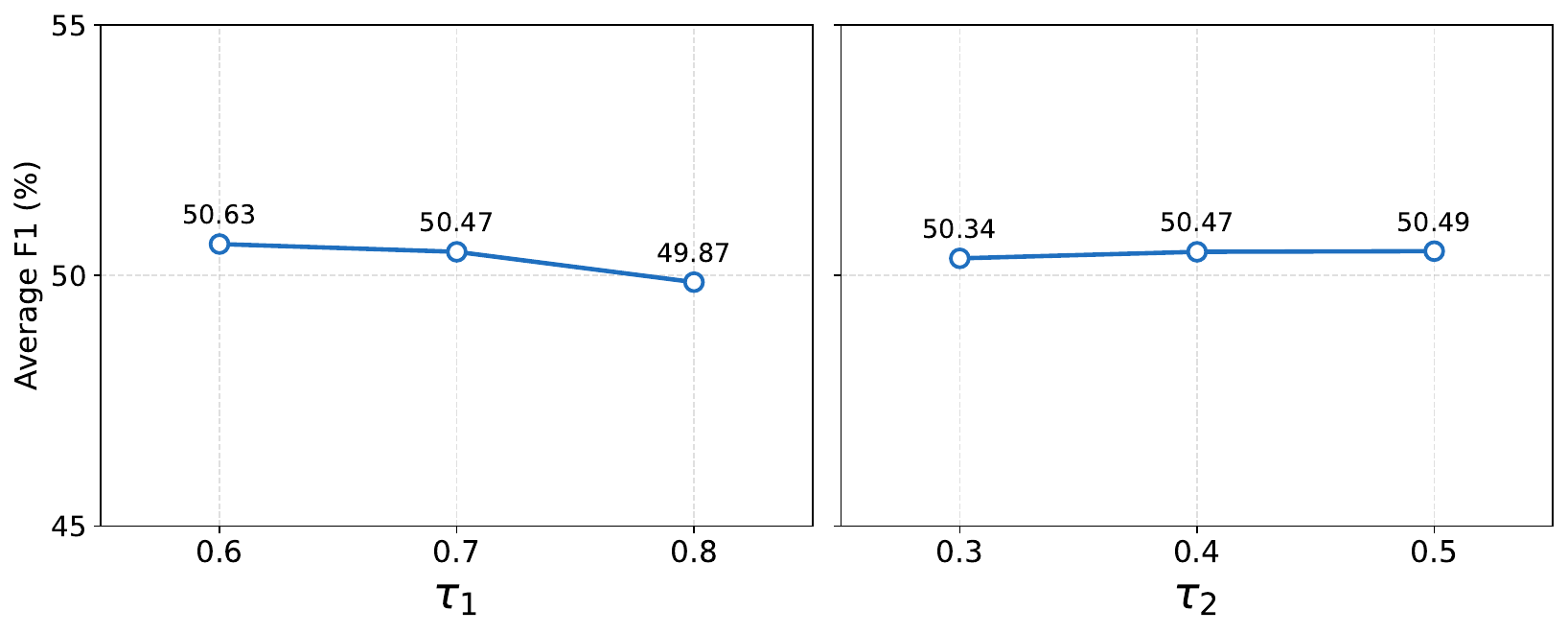}
\caption{Average F1 on the evaluation data of the training datasets when varying $\tau_1$ (left) and $\tau_2$ (right).}
\label{fig:threshold_ablation}
\end{figure}

\javier{Looking at the number of valid traces, we first observe that our variations change the total number of generated examples by at most} 
6.5\%. 
\javier{Then, we check changes to the model's accuracy when training with the newly generated traces.} To avoid leaking the zero-shot benchmark into threshold selection, sensitivity is evaluated on at most 1{,}000 instances sampled from the evaluation data of the training datasets. As shown in Figure~\ref{fig:threshold_ablation}, F1 varies within 0.8\% across all settings, and within 0.2\% for $\tau_2$, indicating that performance is insensitive to the thresholds within the plausible range.

\section{Comparison with Additional UIE Baselines}

\textbf{Comparison with instruction-tuned UIE models:} We adopt TA-MoELoRA~\cite{ecai} as the primary UIE baseline in Table~2, given its state-of-the-art results on the zero-shot benchmark. Following the zero-shot dataset splits used in KnowCoder~\cite{knowcoder}, we further compare SAMPO with three instruction-tuned UIE models, the 7B versions of UniNER~\cite{universalner}, KnowCoder, and GoLLIE~\cite{gollie}. The evaluation covers CrossNER~\cite{crossner}, MIT-Movie and MIT-Restaurant~\cite{mit_movie_restaurants}, GIDS~\cite{gids}, and CASIE~\cite{casie}. This subset differs from the main benchmark in task composition, as seven of the nine datasets are NER tasks. There are certain biases in this comparison, as the compared models build on different backbones and are trained on different datasets. As shown in Table~\ref{tab:zs_results_compare}, SAMPO surpasses both UniNER and KnowCoder on all compared datasets. GoLLIE and TA-MoELoRA offer a closer comparison, as both are trained on the same task collection from which SAMPO derives its preference pairs. SAMPO surpasses GoLLIE on all nine datasets and TA-MoELoRA on seven of nine, reaching an average of 72.2\% $F_1$. These results are consistent with the findings in RQ1, as the advantage of reasoning-enhanced inference over instruction-tuned models holds beyond the main benchmark.

\begin{table}[!t]
\centering
\caption{Comparison of SAMPO with instruction-tuned UIE models under the zero-shot setting. Best F1 values are highlighted in bold.}
\resizebox{0.95\linewidth}{!}{
\label{tab:zs_results_compare}
\begin{tabular}{|l|c|c|c|c|c|}
\toprule
 & \textbf{UniNER} & \textbf{KnowCoder} & \textbf{GoLLIE} & \textbf{TA-MoELoRA} & \textbf{SAMPO (Ours)} \\ \midrule
AI & $62.3$ & $60.3$ & $59.1$ & $57$ & $\boldsymbol{65.9}$\\
Literature & $67.4$ & $61.1$ & $62.7$ & $67.5$ & $\boldsymbol{70}$ \\
Music & $69$ & $70$ & $67.8$ & $72.7$ & $\boldsymbol{76.5}$\\
Politics & $64.5$ & $72.2$ & $57.2$ & $58.6$ & $\boldsymbol{74.9}$\\
Science & $66.9$ & $59.1$ & $55.5$ & $52$ & $\boldsymbol{72.7}$\\
Movie & $54.2$ & $50$ & $63$ & $64.7$ & $\boldsymbol{75.6}$\\
Restaurants & $16$ & $48.2$ & $43.4$ & $52.6$ & $\boldsymbol{69.2}$ \\
GIDS & - & $25.5$ & $64.3$ & $\boldsymbol{79.8}$ & $78.5$ \\
CASIE\textsubscript{EE} & - & $58.2$ & $55.1$ & $\boldsymbol{68}$ & $66.6$\\ \hline
\rule{0pt}{2.6ex}Average & - & $56.1$ & $58.7$ & $63.6$ & $\boldsymbol{72.2}$\\ 
\bottomrule
\end{tabular}}
\end{table}

\textbf{Comparison with reasoning-based UIE models:} MR-UIE~\cite{li2025mr} is the closest reasoning-based counterpart to SAMPO, training a Qwen3-8B backbone with GRPO on data sampled from IEPile~\cite{iepile}. As the training data differ, several of its supervised training sets serve as zero-shot evaluation sets in the adopted benchmark. Furthermore, its implementation details are not released at the time of writing, leaving reproduction infeasible. Its evaluation mainly targets the supervised setting, and among the five zero-shot sets, only the Politics and Music domains of CrossNER appear in the adopted benchmark. We therefore compare against its reported numbers on the overlapping zero-shot sets, where MR-UIE obtains an aggregated F1 of 62.2\% while SAMPO reaches 74.9\% and 76.5\% on the two domains, respectively. Overall, SAMPO outperforms both the instruction-tuned and the reasoning-based UIE models under comparison.

\revb{\textbf{Comparison within the same model family:} In Table~2 of the main paper, SAMPO and TA-MoELoRA build on different backbones, Qwen3-VL-8B and CodeLlama-7B, respectively. The improvement of SAMPO over TA-MoELoRA could therefore be partly attributed to the stronger backbone. To assess the contribution of the backbone, we additionally train LoRA and TA-MoELoRA on Qwen3-VL-8B-Instruct, using the GoLLIE training split in the same task format as SAMPO. We adopt the Instruct variant because these baselines are trained with answer-only supervision, without reasoning traces. As shown in Table~\ref{tab:same_backbone}, they achieve 46.9\% and 47.1\% overall F1 on Qwen3-VL-8B-Instruct, compared with 45.6\% and 55.6\% on CodeLlama-7B. Replacing the backbone thus does not substantially improve the answer-only methods. This indicates that the advantage of SAMPO cannot be attributed to the backbone alone. Since TA-MoELoRA performs better on CodeLlama-7B, we report its original setting in the main results.}

\begin{table}[!t]
\centering
\caption{Zero-shot F1 (\%) by task
type across backbones.}
\label{tab:same_backbone}
\resizebox{\linewidth}{!}{
\begin{tabular}{llccccc}
\toprule
Backbone & Method & NER & RE & EE & EAE & Overall \\
\midrule
CodeLlama-7B & LoRA & 55.5 & 22.8 & 50.2 & 51.6 & 45.6 \\
 & TA-MoELoRA & 57.9 & 50.3 & 60.1  & \textbf{53.8} & 55.6 \\
\midrule
Qwen3-VL-8B & Direct & 56.0 & 56.1 & 60.4 & 46.4 & 55.4 \\
(Instruct) & LoRA & 54.8 & 26.4 & 54.5 & 52.7 & 46.9 \\
 & TA-MoELoRA & 54.6 & 26.3 & 57.2 & 53.1 & 47.1 \\
\midrule
Qwen3-VL-8B & Direct & 60.0 & 68.7 & \textbf{66.2} & 49.1 & 61.8 \\
(Thinking) & SFT & 61.4 & 68.1 & 65.4 & 50.2 & 62.4 \\
& SAMPO & \textbf{62.6} & \textbf{69.9} & 62.4 & 53.6 & \textbf{63.5} \\
\bottomrule
\end{tabular}}
\end{table}

\revb{\section{Analysis of the EE Performance Drop}
All fine-tuned variants fall below direct inference on EE (Table~2 of the main paper), mainly on CASIE and PHEE. One possible factor is the coverage of the training data: EE is trained only on ACE05 news, whereas the test sets cover cybersecurity (CASIE) and pharmacovigilance (PHEE). By contrast, EAE, which is trained on ACE05 and RAMS and evaluated on the same datasets, improves under all fine-tuned variants. This contrast suggests that the EE degradation reflects the limited domain diversity of its training data.}

\revb{\section{Length-Matched Baselines}
A simpler way to reduce reasoning cost is to tighten the thinking budget at inference time. To compare SAMPO with this alternative at the same cost, we lower the budget of Direct Reasoning and SFT from 1024 to 760 tokens (SAMPO's average thinking length) by truncating their reasoning traces before generating the final answer. As shown in Table~\ref{tab:length_matched}, enforcing this cap lowers overall F1 for both baselines, with the largest drop on RE, and both remain below SAMPO. Matching SAMPO's thinking length alone therefore does not match its performance, indicating that its gains stem from more concise reasoning rather than shorter traces.}

\begin{table}[htbp]
\centering
\caption{Zero-shot F1 (\%) with thinking budgets of 1024 and 760 tokens. 760 tokens matches the average thinking length of SAMPO.}
\label{tab:length_matched}
\begin{tabular}{lccccc}
\toprule
 & \multicolumn{2}{c}{Direct}
 & \multicolumn{2}{c}{SFT} & SAMPO \\
\cmidrule(lr){2-3}\cmidrule(lr){4-5}
 & 1024 & 760 & 1024 & 760 & \\
\midrule
NER & 60.0 & 59.7 & 61.4 & 61.4
  & \textbf{62.6} \\
RE & 68.7 & 66.9 & 68.1 & 66.0
  & \textbf{69.9} \\
EE & \textbf{66.2} & 65.7 & 65.4
  & 65.0 & 62.4 \\
EAE & 49.1 & 49.2 & 50.2 & 50.6
  & \textbf{53.6} \\
\midrule
Overall & 61.8 & 61.1 & 62.4 & 61.8
  & \textbf{63.5} \\
\bottomrule
\end{tabular}
\end{table}

\section{Code and Data Sharing}
Our code, including the preference-pair construction, the process-bounded masked DPO training, and the evaluation, is publicly available at \url{https://github.com/lubingzhiguo/SAMPO}. The constructed preference corpus can only be partially released due to the licensing of ACE05~\cite{ace2005}, OntoNotes 5~\cite{ontonotes5}, and TACRED~\cite{tacred}. These are distributed by the Linguistic Data Consortium and cannot be redistributed by us. We use these datasets because they are widely adopted for information extraction studies, together covering NER, RE, EE, EAE, and slot filling, and included in the GoLLIE \citep{gollie} training split, which is also adopted by \citet{ecai}.

\revb{\section{Manual Audit of Reasoning Traces}}

\revb{As F1 evaluates only the final answer, it does not reflect intermediate reasoning. To examine where SAMPO’s reduction in thinking tokens comes from and whether it affects reasoning quality, we conduct a blind manual audit of the traces from Direct Reasoning and SAMPO.
\paragraph{Setup.}
We sample 50 instances across all 26 zero-shot settings and collect paired reasoning traces from Direct Reasoning and SAMPO (100 traces total). Traces are shuffled and anonymized prior to annotation.}

\revb{\paragraph{Annotation Criteria.}
Each trace is annotated along three dimensions:
\begin{itemize}
    \item \textit{Schema adherence}: a trace is \textit{faithful} if it applies the schema correctly on ambiguous cases, \textit{misapplied} if it cites the schema but makes decisions that contradict it, and \textit{ignored} if its decisions rely only on general knowledge or use labels outside the schema.
    \item \textit{Repetition}: how often a trace revisits the same point without new evidence, labelled \textit{none}, \textit{mild} (once or twice) or \textit{severe} (three times or more).
    \item \textit{Early stopping}: whether reasoning terminates within the thinking budget. A trace is \textit{stopped} if it ends within the thinking budget, \textit{truncated} if it reaches the budget, and \textit{premature} if it ends without considering a gold item.
\end{itemize}}

\revb{Table~\ref{tab:audit} summarizes the results. In terms of efficiency, SAMPO produces fewer traces with repetition (both severe and overall) and terminates autonomously more often rather than exhausting the thinking budget. In terms of quality, this token reduction does not come at the cost of more premature stopping, which remains rare for both models, and schema adherence is comparable between the two models.
Together, these results suggest that the shorter traces of SAMPO reflect less redundant reasoning rather than omitted
reasoning.}

\begin{table}[htbp]
\centering
\caption{Audit of 100 reasoning traces
on 50 paired instances.}
\label{tab:audit}
\begin{tabular}{llcc}
\toprule
Criterion & Label & Direct & SAMPO \\
\midrule
\multirow{3}{*}{\shortstack[l]{Schema\\
  adherence}}
  & Faithful & 43 & 40 \\
  & Misapplied & 7 & 9 \\
  & Ignored & 0 & 1 \\
\midrule
\multirow{3}{*}{Repetition}
  & None & 2 & 13 \\
  & Mild & 7 & 12 \\
  & Severe & 41 & 25 \\
\midrule
\multirow{3}{*}{\shortstack[l]{Early\\
  stopping}}
  & Stopped & 7 & 25 \\
  & Premature & 0 & 2 \\
  & Truncated & 43 & 23 \\
\bottomrule
\end{tabular}
\end{table}

\section{Analysis of Reasoning Behaviour}

This section examines full generated sequences from three models on the same instance: the Qwen3 \textit{Thinking} variant without fine-tuning (Direct Reasoning, Cases~\ref{case:ner_direct}, \ref{case:re_direct1}, and \ref{case:re_direct2}), and two models trained on Budget-aware Preference corpus $\mathcal{P}_{\mathrm{C+E}}$, one with the standard DPO objective (Cases~\ref{case:ner_pc_e_std}, \ref{case:re_c_e_std1}, and \ref{case:re_c_e_std2}) and one with our Process-Bounded Masked objective (SAMPO, Cases~\ref{case:ner_c_e_masked}, \ref{case:re_c_e_masked1}, and \ref{case:re_c_e_masked2}). In each case the end-of-thinking token \textit{</think>} is marked by a horizontal divider: text above it is the thinking block, text below it is the predicted answer. The examples were selected to illustrate behaviours identified in RQ2-RQ3.

The first observation concerns length. The Direct Reasoning traces in Cases~\ref{case:ner_direct} and~\ref{case:re_direct1} are truncated by the generation budget $L$ without concluding: the model reaches the correct conclusion early but keeps re-examining it until the budget is exhausted. Both preference-trained variants produce visibly shorter traces on these instances, consistent with the reduction in average thinking tokens reported in Table~2 of the main paper.

In all three cases the standard DPO trace reaches the correct conclusion; after the end-of-thinking token, however, we observe three distinct behaviours. First, the answer omits the prediction: in Case~\ref{case:ner_pc_e_std}, the trace derives \emph{hemianopia} as a \textsc{ClinicalEntity} and concludes accordingly, yet the answer is empty. Second, the answer contradicts the trace: in
Case~\ref{case:re_c_e_std1}, the thinking block identifies the correct relation, but the answer returns an
empty list and defends it with reasoning that conflicts with the trace itself. Third, the answer costs additional thinking tokens: in Case~\ref{case:re_c_e_std2}, the prediction is correct, but the model
continues reasoning past the end-of-thinking token before producing the final list. Across all three behaviours, the reasoning trace yields the correct conclusion, while the answer fails to preserve it. The degradation under the standard objective thus reflects an inconsistency between the reasoning and the answer.

Across these examples, SAMPO exhibits none of these behaviours: the reasoning concludes at the end-of-thinking token, and the answer contains only the structured output consistent with the trace (Cases~\ref{case:ner_c_e_masked}, \ref{case:re_c_e_masked1} and~\ref{case:re_c_e_masked2}).
 
\onecolumn

\casestudy{Recognizing a clinical entity in E3C} 
Input Sentence: The patient however still retains a right unilateral nasal hemianopia after two years of follow-up.
\begin{casebox}[label={case:ner_direct}]{Direct Reasoning}{\correctbadge}
\begin{trace}
We are given a text: "The patient however still retains a right unilateral nasal hemianopia after two years of follow-up ."

We are to extract entities of type `ClinicalEntity` as defined.

The definition of `ClinicalEntity` includes: 
  Examples: tumor, tumour, vomiting, swelling, epistaxis, ascites, headache, fever, cyst, diplopia.

We note that the text contains the word "hemianopia", which is a condition of vision loss. However, we must check if it is one of the examples.

Looking at the examples: 
  tumor, tumour, vomiting, swelling, epistaxis, ascites, headache, fever, cyst, diplopia.

"Hemianopia" is not explicitly listed. But note that the class definition says: 
  "A definite pathologic process with a characteristic set of signs and symptoms."

Hemianopia is a condition (a visual field defect) and it is a pathologic process. However, the examples given are limited. 

But note: the problem says "Examples: ...", meaning that these are examples of what we might expect, but the class is defined to capture any such entity. 

However, the problem states: 
  "identify and extract the following entity types based on the given guidelines"

And the guidelines are provided as the `ClinicalEntity` class.

But note: the examples given are a subset. The problem does not say that we should only extract the exact words in the examples. Instead, the class is defined by the description.

Therefore, we must determine if "hemianopia" is a clinical entity.

Hemianopia is a clinical term for a loss of half the visual field, which is a symptom. It is a pathologic process.

But let's check the provided examples: 
  The examples include: tumor, tumour, vomiting, swelling, epistaxis, ascites, headache, fever, cyst, diplopia.

Hemianopia is not in the examples, but it is a similar type of symptom.

However, note the instruction: 
  "You should identify and extract the following entity types based on the given guidelines"

The guidelines say: 
  "A definite pathologic process with a characteristic set of signs and symptoms"

Hemianopia is such a process.

But the problem is: the class is defined to have the `span` as a string that is one of the examples? 

Wait, the class definition for `ClinicalEntity` has:
    span: str  \# Such as: "tumor", "tumor", "vomiting", ...

This suggests that the `span` should be the exact word or phrase that matches one of the examples. However, note that the examples are provided as examples, but the class definition is broader.

But the problem says: 
  "Examples: tumor, tumour, vomiting, swelling, epistaxis, ascites, headache, fever, cyst, diplopia."

It does not say "only these". It says "Examples: ...", meaning that these are examples, but the class is defined to capture any such entity.

However, the task is to extract entities that are of the type `ClinicalEntity`. So we must look for any term that fits the description.

But note: the problem says "extract named entities of specific types", and the type is `ClinicalEntity`. The description of `ClinicalEntity` is that it's a definite pathologic process.

In the text, we have "hemianopia". Is "hemianopia" a clinical entity? Yes.

But the problem does not provide a list of all possible terms. So we have to rely on the description.

However, the examples given are specific. The problem states that the `span` should be the exact substring from the text.

So we must check: does "hemianopia" match the description? Yes.

But wait: the problem says the examples are "tumor, tumour, vomiting, ...". Notice that "tumour" is a variant spelling. Similarly, "hemianopia" is a specific term.

However, the examples do not include "hemianopia", so how do we know to extract it?

We must rely on the description: "A definite pathologic process with a characteristic set of signs and symptoms."

Hemianopia is a symptom (or a sign) of a pathologic process. Therefore, it fits.

But note: the problem says "Examples: ...". This is to illustrate what kind of entities we are looking for. The actual list of entities we are to extract is any term that fits the description.

So we should extract "hemianopia".

But let's see the context: the text says "right unilateral nasal hemianopia". The term is "hemianopia", but note that the entire phrase is "right unilateral nasal hemianopia", but the entity we are to extract is the specific condition.

The problem says: the `span` is the
\end{trace}
\thinkmark
\begin{trace}
[{"label": "ClinicalEntity", "span": "hemianopia"}]
\end{trace}
\end{casebox}

\begin{casebox}[label={case:ner_pc_e_std}]{Standard DPO}{\wrongbadge}
\begin{trace}
We are given a text: "The patient however still retains a right unilateral nasal hemianopia after two years of follow-up."

We are to extract ClinicalEntity. The ClinicalEntity is defined as: "A definite pathologic process with a characteristic set of signs and symptoms. Examples: tumor, tumour, vomiting, swelling, epistaxis, ascites, headache, fever, cyst, diplopia."

Looking at the text, we have the word "hemianopia". 

Hemianopia is a condition where there is a loss of vision in half of the visual field. It is a neurological condition and falls under the category of a pathologic process with signs and symptoms.

Therefore, "hemianopia" should be extracted as a ClinicalEntity.

Check the text: 
- The exact substring is "hemianopia".

We note that the example entities are like "tumor", "vomiting", etc. Hemianopia is a medical term for a visual field defect, so it fits.

Thus, we have one entity: 
  label: ClinicalEntity
  span: "hemianopia"

Now, let's write the JSON.
\end{trace}
\thinkmark
\begin{trace}
[]
\end{trace}
\end{casebox}

\begin{casebox}[label={case:ner_c_e_masked}]{SAMPO}{\correctbadge}
\begin{trace}
We are given a text: "The patient however still retains a right unilateral nasal hemianopia after two years of follow-up."

We need to extract named entities of type `ClinicalEntity` which is defined as a definite pathologic process with a characteristic set of signs and symptoms.

Looking at the text, the key term is "hemianopia". 

Definition of hemianopia: It is a neurological condition characterized by loss of half of the visual field in both eyes. It is a symptom of neurological disorders.

According to the guidelines, examples include: tumor, tumour, vomiting, swelling, epistaxis, ascites, headache, fever, cyst, diplopia.

Hemianopia is a visual field defect and falls under the category of a pathologic process with characteristic signs and symptoms.

Therefore, "hemianopia" should be extracted as a ClinicalEntity.

We note that the text says "right unilateral nasal hemianopia". The term "hemianopia" is the specific condition.

So we extract:
- label: "ClinicalEntity"
- span: "hemianopia"

We must return a JSON list with one element.

No other clinical entities are present in the text.

Thus, the output should be:
[{"label": "ClinicalEntity", "span": "hemianopia"}]
\end{trace}
\thinkmark
\begin{trace}
[{"label": "ClinicalEntity", "span": "hemianopia"}]
\end{trace}
\end{casebox}

\casestudy{Assigning a MessageTopic relation in SemEval}
Input Sentence: the commission has published an annual report giving a summary of committee activities during the previous year.

\begin{casebox}[label={case:re_direct1}]{Direct Reasoning}{\correctbadge}
\begin{trace}
We are given:
  Entities: 
    - "report": Entity
    - "activities": Entity

  Text: "the commission has published an annual report giving a summary of committee activities during the previous year."

We need to find relationships between these entities (or any other entities mentioned? But note: the problem says "any entity pairs" based on the given labels and definitions, but we are only provided with two entities in the list: "report" and "activities"). However, note that the text mentions "committee activities", but the entity list only has "activities" (which is the same as the entity "activities" in the list). Also note that "report" is present.

But note: the problem says "Identify all valid relationships between any entity pairs based on the given labels and definitions." and we are only to consider the entities provided in the list (which are "report" and "activities"). However, the text might have other entities? But the instruction says: "You are given: (1) A list of entities with their types." and the list only has two: "report" and "activities".

Therefore, we only care about the relationship between "report" and "activities" (if any) and possibly other relationships that involve these two entities with other entities? But note the problem: the list of entities is fixed. So we are to consider only the two entities provided.

However, note: the problem says "any entity pairs", meaning any two entities from the given list? But the list only has two. So we must check the relationship between "report" and "activities".

Let's break down the text:

"The commission has published an annual report giving a summary of committee activities during the previous year."

We are interested in:
  - "report" (which is an entity of type Entity)
  - "activities" (which is an entity of type Entity)

What is the relationship?

The sentence says: "an annual report giving a summary of committee activities"

This means the report contains (or is about) the committee activities.

Looking at the labels:

  MessageTopic: links a message to its topic. 
      Example: 'the lecture was about semantics'

  ContentContainer: describes an object stored in a container. Not fitting.

  ProductProducer: connects products with their producers. Not here.

  ... others don't seem to fit.

But note: the report is a message (it's written) and the topic of the report is the committee activities.

So we can say:
  The report (arg1) has topic (arg2) the committee activities.

However, note the entity name: we have "activities" as an entity. But the text says "committee activities". Does "committee activities" count as the same entity? 

The problem states: 
  Entities: 
    - "report": Entity
    - "activities": Entity

So the entity "activities" is given, and it's a standalone entity. The text uses "committee activities". But we are to treat "activities" as the entity. The context of the entity might be that "activities" is the entity representing the concept of committee activities? 

Given the problem, we have to map the text to the provided entities. The entity "activities" is the one we are given, so we assume that the phrase "committee activities" refers to the entity "activities".

Therefore, we can have:

  head: "report", tail: "activities", relation: "MessageTopic"

But let's check if there's another possibility.

The report is the message, and the activities are the topic.

Alternatively, is there a ContentContainer? 
  The report is containing the summary of activities? But note the label: ContentContainer is for "an object entity is physically stored in a delineated area of space". The report is the container? Or the activities are stored in the report? 

Actually, the report is a container for the content (the summary of activities). So the activities (as content) are in the report. But note: the ContentContainer relation is defined as: "an object entity is physically stored in a delineated area of space". The report is the container? Then the content (the activities) would be the object? But the entity "activities" is the content, and the report is the container.

So we could have:

  ContentContainer: 
      arg1 = "activities" (the object stored in the container)
      arg2 = "report" (the container)

But note the example: "a bottle full of honey was weighed." -> here the honey is the object and the bottle is the container.

In our case, the report is the container and the activities are the content? But the activities are not physically stored in the report? Actually, the activities are described in the report (in text). However, the relation ContentContainer is defined for physical storage.

But the report is a physical document? It contains the text. So the text of the activities is stored 
\end{trace}
\thinkmark
\begin{trace}
[
  {"head": "report", "tail": "activities", "relation": "MessageTopic"}
]
\end{trace}
\end{casebox}

\begin{casebox}[label={case:re_c_e_std1}]{Standard DPO}{\wrongbadge}
\begin{trace}
We are given two entities: "report" and "activities", both of type Entity.
 The text: "the commission has published an annual report giving a summary of committee activities during the previous year."

 We need to find relationships between these entities (and possibly others? but the entities list only has these two).

 Let's break down the text:

 - The commission published a report.
 - The report gives a summary of committee activities.

 The entities we have are:
   - report
   - activities

 We are to look for a relationship between these two.

 Possible relations:

 1. MessageTopic: This links a message to its topic. 
    - The report is a message that gives a summary of committee activities. So the topic of the report is "committee activities".
    - However, note that the entity "activities" is given as "committee activities", so we can consider that the report's topic is activities.

    But note: the text says "giving a summary of committee activities". So the report is about the activities.

    Therefore, we can have:
        head: report, tail: activities, relation: MessageTopic

 2. Other relations? 
    - ContentContainer: doesn't seem to fit (we don't have a container for the report).
    - ProductProducer: the commission is the producer? but the relation is between product and producer. Here, the product would be the report and the producer the commission, but we don't have commission as an entity in our list. So we ignore.
    - EntityDestination: not applicable.
    - Else: we have a candidate so we don't use this.
    - MemberCollection: doesn't fit.
    - ComponentWhole: doesn't fit.
    - InstrumentAgency: doesn't fit.
    - CauseEffect: doesn't seem to have a causal link.

 Therefore, the only valid relationship is MessageTopic.

 However, note that the entity "activities" is specified as "committee activities". The text says "committee activities", so we have the entity as "activities" (which we assume represents "committee activities").

 So we create the relationship:
   head: report, tail: activities, relation: MessageTopic

 But note: the problem says "if no relation exists for a pair, do not include it". We have a relation for this pair.

 However, we must be cautious: the text says the report "giving a summary of committee activities". So the topic of the report is the committee activities.

 Thus, the output should be:
   [
      {"head": "report", "tail": "activities", "relation": "MessageTopic"}
   ]

 Let's check if there are other relationships? We have only two entities.

 But note: the text also mentions "commission", but it's not in the entity list. So we don't consider it.

 Therefore, we return the above list.
\end{trace}
\thinkmark
\begin{trace}
[]

**Explanation:**  
After analyzing the given text and entities, no valid relationship exists between the provided entities ("report" and "activities") based on the defined relation labels.  

- The text states: *"the commission has published an annual report giving a summary of committee activities during the previous year."*  
- While the report *mentions* committee activities, the **MessageTopic** relation requires a direct topic link (e.g., "the lecture was about semantics"). Here, the report **summarizes** activities but does not explicitly frame them as the *topic* of the report.  
- None of the other relation types (e.g., ContentContainer, ProductProducer) apply, as there is no container, producer, or causal link between these entities.  
- The entity "activities" is implicitly tied to "committee activities," but the provided entity list only includes "activities" (without qualifiers), making a precise relation invalid per the labels.  

Thus, no relationship satisfies the criteria, and the output is an empty list.
\end{trace}
\end{casebox}

\begin{casebox}[label={case:re_c_e_masked1}]{SAMPO}{\correctbadge}
\begin{trace}
We are given:
Entities: 
  - "report": Entity
  - "activities": Entity

Text: "the commission has published an annual report giving a summary of committee activities during the previous year."

We need to find relationships between these entities.

Let's break down the text:

The sentence says: 
  - The commission published a report.
  - The report gives a summary of committee activities.

We have two entities: "report" and "activities".

What relation can we draw?

Looking at the labels:

- MessageTopic: links a message to its topic. 
  The report is a message (written) and the topic would be the committee activities? 
  But note: the report is giving a summary of activities, so the topic of the report is the activities.

- ContentContainer: doesn't seem to fit.

- MemberCollection: doesn't fit.

- ProductProducer: the commission is the producer of the report, but we don't have an entity for the commission.

- EntityOrigin: not directly applicable.

- ComponentWhole: not applicable.

- InstrumentAgency: not applicable.

- CauseEffect: not evident.

- EntityDestination: not applicable.

- Else: if none of the above.

But note: the text says the report is giving a summary of committee activities. So the report's topic is the activities.

Therefore, we can use MessageTopic.

Relation: 
  arg1: "report" (the message)
  arg2: "activities" (the topic)

So we have:
  head: "report", tail: "activities", relation: "MessageTopic"

Are there any other relations?

We don't have an entity for "commission", so we cannot form a relation for ProductProducer (which would be commission as producer and report as product). But the problem states we only have two entities: report and activities.

Therefore, the only relation we can extract is MessageTopic.

Output format:
[
  {"head": "report", "tail": "activities", "relation": "MessageTopic"}
]
\end{trace}
\thinkmark
\begin{trace}
[
  {"head": "report", "tail": "activities", "relation": "MessageTopic"}
]
\end{trace}
\end{casebox}

\casestudy{Identifying a person's birthplace in GIDS}
Input Sentence: Nicolae Herlea (b. 28 August 1927, Bucharest ) is a Romanian operatic baritone, particularly associated with the Italian repertory, especially the role of Rossini's Figaro, which he sang around 550 times during his career.
\begin{casebox}[label={case:re_direct2}]{Direct Reasoning}{\correctbadge}
\begin{trace}
Okay, let me see. I need to figure out the relationships between the entities provided based on the given text. The entities are "Nicolae Herlea" as a Person and "Bucharest" as a Place.

First, let's read the text again: "Nicolae Herlea (b. 28 August 1927, Bucharest ) is a Romanian operatic baritone, particularly associated with the Italian repertory, especially the role of Rossini's Figaro, which he sang around 550 times during his career."

The task is to find valid relationships using the defined relations: GraduatedFrom, PlaceOfDeath, HasDegree, PlaceOfBirth.

Looking at the entities, we have a Person and a Place. Let's check the text for mentions of birth, death, graduation, or degrees.

The text starts with "Nicolae Herlea (b. 28 August 1927, Bucharest)". The "b." here stands for "born", so that's his birth date. So the PlaceOfBirth relation would connect Nicolae Herlea to Bucharest. That's one relationship.

Are there any other relations? Let's check the other definitions. GraduatedFrom is about where someone graduated. The text doesn't mention any educational institution where he graduated. PlaceOfDeath is where he died, but the text only gives his birth date, no death information. HasDegree relates to educational degrees, but the text mentions he's a baritone and performed roles, not degrees he held.

So the only valid relation here is PlaceOfBirth between Nicolae Herlea and Bucharest.

Wait, the text says "b. 28 August 1927, Bucharest" so the birthplace is Bucharest. So the relation is PlaceOfBirth with arg1 as Nicolae Herlea and arg2 as Bucharest.

Double-checking the labels: PlaceOfBirth connects a person to their birth location. Yes, that's exactly what this is.

No other relations are present. GraduatedFrom isn't mentioned, PlaceOfDeath isn't there, HasDegree isn't in the text. So the only entry should be PlaceOfBirth.
\end{trace}
\thinkmark
\begin{trace}
[
  {"head": "Nicolae Herlea", "tail": "Bucharest", "relation": "PlaceOfBirth"}
]
\end{trace}
\end{casebox}

\begin{casebox}[label={case:re_c_e_std2}]{Standard DPO}{\correctbadge}
\begin{trace}
We are given:
Entities: 
  - "Nicolae Herlea": Person
  - "Bucharest": Place

Text: "Nicolae Herlea (b. 28 August 1927, Bucharest ) is a Romanian operatic baritone, particularly associated with the Italian repertory, especially the role of Rossini's Figaro, which he sang around 550 times during his career."

We need to check for the following relations (based on the labels):
  GraduatedFrom: between a Person and an educational institution (but we don't have any institution mentioned)
  PlaceOfDeath: location of death (not mentioned in the text)
  HasDegree: between a Person and an Educational Degree (not mentioned)
  PlaceOfBirth: between a Person and a Place (birth place)

In the text, we see: "(b. 28 August 1927, Bucharest )"
This indicates that Nicolae Herlea was born in Bucharest.

Therefore, we have a PlaceOfBirth relation:
  head: "Nicolae Herlea" (Person)
  tail: "Bucharest" (Place)
  relation: PlaceOfBirth

We don't have any other relations mentioned. The text does not talk about graduation, death, or degrees.

So the output should be a list with one object.
\end{trace}
\thinkmark
\begin{trace}
Based on the given text and entities, I've analyzed the relationships:

1. The text states: "Nicolae Herlea (b. 28 August 1927, Bucharest)" which explicitly indicates Nicolae Herlea was born in Bucharest.
2. This matches the **PlaceOfBirth** relation definition (connection between a person and their birth location).
3. No other relations are supported:
   - GraduatedFrom: No educational institution mentioned
   - PlaceOfDeath: No death location mentioned
   - HasDegree: No educational degree mentioned

Only one valid relationship exists between the provided entities.

```json
[
  {"head": "Nicolae Herlea", "tail": "Bucharest", "relation": "PlaceOfBirth"}
]
```
\end{trace}
\end{casebox}

\begin{casebox}[label={case:re_c_e_masked2}]{SAMPO}{\correctbadge}
\begin{trace}
We are given:
Entities:
- "Nicolae Herlea": Person
- "Bucharest": Place

Text: "Nicolae Herlea (b. 28 August 1927, Bucharest ) is a Romanian operatic baritone, particularly associated with the Italian repertory, especially the role of Rossini's Figaro, which he sang around 550 times during his career."

We are to look for relationships from the defined classes:
- GraduatedFrom
- PlaceOfDeath
- HasDegree
- PlaceOfBirth

We note:
- The text says: "Nicolae Herlea (b. 28 August 1927, Bucharest)"
  This indicates that Nicolae Herlea was born in Bucharest.

So we have:
- PlaceOfBirth: (Nicolae Herlea, Bucharest)

Other relationships:
- We don't have information about where he graduated from (GraduatedFrom) or where he died (PlaceOfDeath).
- We don't have any mention of an educational degree (HasDegree).

Therefore, the only valid relationship is PlaceOfBirth.

Output should be a JSON list with one object:
[
  {"head": "Nicolae Herlea", "tail": "Bucharest", "relation": "PlaceOfBirth"}
]

Note: The head and tail are the entity names as given in the entities list.
\end{trace}
\thinkmark
\begin{trace}
[
  {"head": "Nicolae Herlea", "tail": "Bucharest", "relation": "PlaceOfBirth"}
]
\end{trace}
\end{casebox}
\twocolumn

\end{document}